%% file: template.tex
\documentclass{article}

\usepackage{arxiv}

\usepackage[utf8]{inputenc} % allow utf-8 input
\usepackage[T1]{fontenc}    % use 8-bit T1 fonts
\usepackage{hyperref}       % hyperlinks
\usepackage{url}            % simple URL typesetting
\usepackage{booktabs}       % professional-quality tables
\usepackage{amsfonts}       % blackboard math symbols
\usepackage{nicefrac}       % compact symbols for 1/2, etc.
\usepackage{microtype}      % microtypography
\usepackage{lipsum}		% Can be removed after putting your text content
\usepackage{graphicx}
\usepackage[numbers,square]{natbib}
\usepackage{doi}
\usepackage{amssymb}
\usepackage{amsmath}
\usepackage{amsmath,amssymb,amsfonts}
\usepackage{algorithm}
\usepackage{algpseudocode}
\usepackage{graphicx}
\usepackage{textcomp}
\usepackage{xcolor}
\usepackage{svg}
\usepackage{booktabs}
\usepackage{pifont}

\usepackage{url}
\usepackage{tabularx}
\newtheorem{definition}{Definition}
\newtheorem{example}{Example}
\usepackage{subcaption}
\usepackage{multirow}
\usepackage{paralist}
\usepackage{tikz}
\usepackage{nameref}
\usepackage{subcaption}
\usepackage{enumitem}
\usepackage{paralist}

\title{Data-Driven Diagnosis Model Learning through Discretization and Dependency Extraction}

\author{
    \href{https://orcid.org/0000-0002-9470-0811}
    {\includegraphics[scale=0.06]{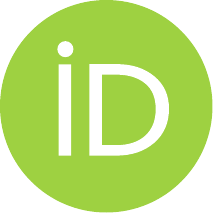}\hspace{1mm}Lukas Moddemann} \\
    Helmut-Schmidt University \\
    Holstenhofweg 85 \\
    22043 Hamburg, Germany \\
    \And
    \href{https://orcid.org/0000-0002-8674-6895}
    {\includegraphics[scale=0.06]{orcid.pdf}\hspace{1mm}Alexander Diedrich} \\
    Helmut-Schmidt University \\
    Holstenhofweg 85 \\
    22043 Hamburg, Germany \\
    \And
    \href{https://orcid.org/0000-0002-8420-6377}
    {\includegraphics[scale=0.06]{orcid.pdf}\hspace{1mm}Ingo Pill} \\
    Graz University of Technology \\
    Rechbauerstraße 12 \\
    8010 Graz, Austria \\
    \And
    \href{https://orcid.org/0000-0002-7812-4279}
    {\includegraphics[scale=0.06]{orcid.pdf}\hspace{1mm}Henrik Sebastian Steude} \\
    prokube GmbH \\
    Konsul-Smidt-Straße 8p \\
    28217 Bremen, Germany \\
    \And
    \href{https://orcid.org/0000-0001-8747-3596}
    {\includegraphics[scale=0.06]{orcid.pdf}\hspace{1mm}Oliver Niggemann} \\
    Helmut-Schmidt University \\
    Holstenhofweg 85 \\
    22043 Hamburg, Germany \\
}

\begin{document}
\maketitle

\begin{abstract}
Model-based diagnosis identifies the underlying causes of abnormal system behaviors and relies on two requirements, namely (i)~operational observations and (ii)~an expressive system representation.
However, in practice, these representations are constructed by domain experts, making their construction and maintenance resource-intensive as system complexity grows.
At the same time, cyber-physical systems continuously generate time-series data that inherently capture the system behavior but remain largely underutilized for diagnosis model learning.
Automatically deriving and maintaining diagnosis models from these data therefore remains an open challenge.

To address this gap, we introduce \textit{DeepAutoDiag} as an integrated methodology. 
It combines sequential discretization, anomaly detection, and component dependency extraction to derive symbolic system representations from time-series data.
Building on previous work, \textit{DeepAutoDiag} introduces topology-oriented sequential state representations and replaces heuristic component mappings with dependencies learned directly from the discretization models.
These dependencies are derived by explainability methods, such as TimeSHAP, that identify the input signals relevant to each learned symbolic state. 
The relevance scores are combined with state-conditioned deviations from nominal signal behavior to select diagnostically relevant components for the current observation.
The resulting symbolic modes, anomaly symptoms, and component dependencies are encoded in predicate logic and used for root-cause reasoning within a satisfiability solver.

We evaluate our methodology on three systems of varying complexity.
These consist of two cyber-physical system benchmarks and a real-world application using data from the International Space Station. 
The results demonstrate that \textit{DeepAutoDiag} can derive diagnostically useful system descriptions from time-series data without requiring manually specified diagnosis models.
Our approach thus reduces the need for manual diagnosis model construction while preserving the interpretability of consistency-based diagnosis.
\end{abstract}

% keywords can be removed

\input{chapter/1_introduction}
\input{chapter/2_1_Motivation}
\input{chapter/2_problem_statement}
\input{chapter/3_related_work}
\input{chapter/4_background}
\input{chapter/5_method}
\input{chapter/6_evaluation}
\input{chapter/7_discussion}
\input{chapter/8_conclusion}
\section*{Acknowledgements}
This research paper is funded by dtec.bw---Digitalization and Technology Research
Center of the Bundeswehr. dtec.bw is funded by the European Union---NextGenerationEU.

\section*{Declaration of GenAI and AI-assisted 
technologies in the manuscript preparation process}

During the preparation of this work, the authors used 
ChatGPT to improve the language, readability, and 
structure of the manuscript. After using this tool, 
the authors reviewed and edited the content as needed 
and take full responsibility for the content of the 
published article.

\bibliographystyle{IEEEtran}
\bibliography{references}  %%% Uncomment this line and comment out the ``thebibliography'' section below to use the external .bib file (using bibtex) .

%%% Uncomment this section and comment out the \bibliography{references} line above to use inline references.
% \begin{thebibliography}{1}

% 	\bibitem{kour2014real}
% 	George Kour and Raid Saabne.
% 	\newblock Real-time segmentation of on-line handwritten arabic script.
% 	\newblock In {\em Frontiers in Handwriting Recognition (ICFHR), 2014 14th
% 			International Conference on}, pages 417--422. IEEE, 2014.

% 	\bibitem{kour2014fast}
% 	George Kour and Raid Saabne.
% 	\newblock Fast classification of handwritten on-line arabic characters.
% 	\newblock In {\em Soft Computing and Pattern Recognition (SoCPaR), 2014 6th
% 			International Conference of}, pages 312--318. IEEE, 2014.

% 	\bibitem{hadash2018estimate}
% 	Guy Hadash, Einat Kermany, Boaz Carmeli, Ofer Lavi, George Kour, and Alon
% 	Jacovi.
% 	\newblock Estimate and replace: A novel approach to integrating deep neural
% 	networks with existing applications.
% 	\newblock {\em arXiv preprint arXiv:1804.09028}, 2018.

% \end{thebibliography}

\end{document}

%% file: chapter/1_introduction.tex
\section{Introduction}\label{sec:Intro}

Cyber-Physical Systems~(CPSs) increasingly operate as systems of systems in which autonomous agents, control units, and interacting subsystems are integrated, adapted, and operated under dynamic conditions~\cite{lee2008cyber}.
For fault diagnosis, this variability poses a particular challenge.
Identifying the true cause of a malfunction requires an explicit, up-to-date system model that captures diagnostically relevant dependencies between system elements and their observable behavior~\cite{reiter1987theory, rodler2022should}.
Such models are constructed manually by domain experts, making their construction and maintenance increasingly labor-intensive as systems grow in complexity and evolve over their lifecycle~\cite{darwiche2000model, feldman2010approximate}.
Without corresponding updates, these models may become inconsistent with the actual system, leading to incorrect or missed diagnoses.
Autonomous platforms such as those developed under DARPA's NOMARS program~\cite{darpa_nomars} for unmanned long-duration maritime operation illustrate this problem, as their heterogeneity and operational variability make manual diagnostic model maintenance costly.

At the same time, CPSs continuously generate large amounts of multivariate time-series data \cite{garg2021evaluation}.
These data provide valuable information about system behavior, yet they do not directly support diagnostic reasoning. 
Although data-driven models can detect patterns or deviations in observations \cite{garg2021evaluation, lindemann2021survey}, they do not produce the explicit symbolic system descriptions required for consistency-based diagnosis \cite{reiter1987theory}.
This gap between numerical time-series data and logical representations, recognized as an open challenge in model-based diagnosis~\cite{pill2024challenges}, motivates the automated learning of diagnostic system representations.
This requires addressing two main requirements:
\begin{enumerate}[label=\roman*), noitemsep, topsep=0pt]
    \item Continuous multivariate time-series data must be transformed into symbolic system states that capture temporal behavior while providing a structured representation suitable for diagnosis model learning.
    \item The symbolic states must be linked to diagnostically relevant system components, which requires the extraction of component dependencies that are not explicitly represented in the learned discretization models.
\end{enumerate}

To address these challenges, we propose \textit{DeepAutoDiag}, an integrated methodology that derives structured symbolic system states from time-series data and automatically extracts component dependencies for consistency-based diagnosis.
Building on residual- and transition-based symptom indicators~\cite{moddemann2024extracting}, it combines the learned symbolic states and component dependencies into a logical system description used for root-cause reasoning.

In summary, we make the following contributions in this paper.
\begin{inparaenum}[\itshape(i)\upshape]
    \item We extend the SOM-VAE to sequential multivariate time-series data using GRU layers and evaluate the influence of the sequence length on the learned symbolic states, as well as the diagnostic performance of the resulting representations.
    \item  We propose an explainability-based method for extracting component dependencies from the trained discretization model. The model-relevance scores are combined with state-conditioned deviations from nominal signal behavior to select the components that are most relevant to the current observation.
\end{inparaenum}
Together, these contributions extend \textit{Discret2DeepDive}~\cite{moddemann2024extracting} by enabling the automated learning of logical diagnosis models without relying on manually specified component dependencies.
Finally, we present an empirical evaluation of \textit{DeepAutoDiag} across three systems with different structural and fault characteristics, comprising two CPS benchmarks and a real-world application using telemetry data from the International Space Station.

%% file: chapter/2_1_Motivation.tex
\section{Motivation and Research Questions}\label{sec:Motivation}

In consistency-based diagnosis, reasoning is performed over logical representations of the system.
While CPSs continuously produce time-series data during operation, automatically transforming these observations into symbolic representations that are both diagnostically meaningful and structurally organized remains an open challenge \cite{pill2024challenges}.

Discretization offers a way to bridge this gap.
However, many discretization and classification approaches operate on pointwise observations~\cite{hranisavljevic2020discretization, kotsiantis2006discretization}, thereby neglecting temporal dependencies.
Although this may be acceptable for static features, it is generally insufficient for time-series data~\cite{hamdi2022spatiotemporal}, which encode information in temporal patterns such as trends, delays, and state transitions.
Recent work therefore incorporates sequential information into the discretization of time-series data, showing that temporal modeling can benefit the symbolic representations \cite{moddemann2024extracting, overloper2024discretization}.

Following this research direction, \textit{Discret2DeepDive}~\cite{moddemann2024extracting} combines sequential symbolic state learning using recurrent variational autoencoders with residual-based anomaly detection and automata learning to support diagnosis model construction from time-series data.
In this case, symbolic states are used to distinguish operating conditions with different nominal behaviors and component dependencies.
However, semantically similar states are not guaranteed to lie close in the latent space, which limits their interpretability and suitability as a basis for diagnosis.
Topology-preserving representation learning addresses this limitation, as it maps similar observations to neighboring regions of a discrete latent space~\cite{kohonen2002self, trofimov2023learning}.
Therefore, the challenge is to learn structured states from sequential observations while accounting for temporal dependencies, which motivates RQ1.

\textit{RQ1: How can structured latent-space discretization models be adapted to sequential time-series data for learning symbolic system states suitable for automated diagnosis model learning?}

Beyond structuring the symbolic states themselves, constructing a diagnosis model requires knowledge of which system components are diagnostically relevant to each state.
These dependencies determine which component health assumptions enter the logical rules describing nominal system behavior and thus constrain the set of potential fault candidates when an observation contradicts the model.
To automate the extraction of these dependencies, explainability methods can identify which input signals influence the assignment to symbolic states, but signals that are important for a state assignment do not necessarily exhibit abnormal behavior.
Considering their deviations from nominal mode-specific behavior alongside model relevance may therefore improve the selection of components for diagnosis.
This leads to the second research question (RQ2).

\textit{RQ2: How can explainability methods and deviations from nominal behavior be used to derive diagnostically relevant component dependencies from sequential discretization models for consistency-based diagnosis?}

Within our approach, we address RQ1 by adapting the SOM-VAE to sequential time-series data through GRU-based recurrent layers, with the aim of organizing similar system behavior into neighboring symbolic states.
For RQ2, we adapt explainability methods to identify the input signals that are most relevant to each learned symbolic state.
These relevance scores are combined with state-conditioned deviations from nominal signal behavior to select diagnostically relevant components for the current observation.
In the end, the resulting component dependencies are encoded as logical constraints to enable consistency-based diagnosis.

%% file: chapter/2_problem_statement.tex
\section{Running Example}\label{sec:ProblemStatement}

Modern CPSs are equipped with sensors that continuously record process variables. 
The resulting multivariate time-series data constitute the primary source of information for anomaly detection and diagnostic reasoning, where each signal corresponds to a measurement associated with a physical system component.

\begin{figure}[ht]
    \centering
    \begin{minipage}{0.45\textwidth}
        \centering
        \includegraphics[width=0.8\textwidth]{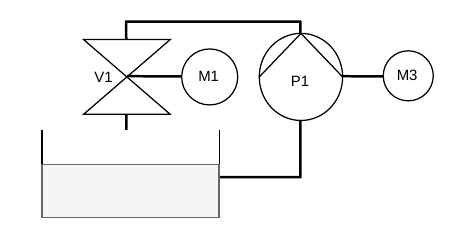}
        \subcaption{Running tank example}
        \label{fig:tank_example}
    \end{minipage}
    \hspace{0.001\textwidth}
    \begin{minipage}{0.45\textwidth}
        \centering
        \includegraphics[width=0.35\textwidth]{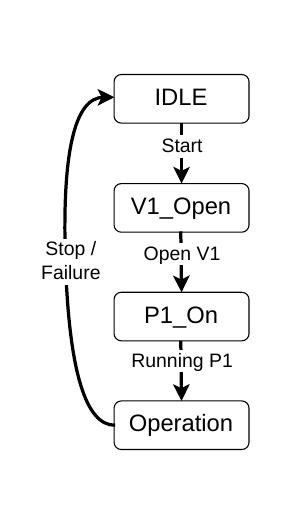}
        \subcaption{Automaton representation of the tank process}
        \label{fig:automata_repr}
    \end{minipage}
    \caption{Running tank example and corresponding simplified automaton representation.}
    \label{fig:running_example}
\end{figure}

Consider a simple water tank model (Fig.~\ref{fig:tank_example}) consisting of a storage tank, a pump \(P_1\), a valve \(V_1\), and sensors \(M_1\) and \(M_3\). 
Sensor \(M_1\) measures the presence of flow downstream of the valve \(V_1\), while sensor \(M_3\) monitors the electrical current of the pump. 
Although the storage tank and connecting pipes are part of the physical process, they are not represented by dedicated signals. 
The diagnosis model therefore considers only components associated with observed signals.
If such unobserved elements are also required within the diagnosis model, they may be incorporated manually by extending the component set and specifying their relations to observable system behavior.

The system operates according to a fixed sequence of operating modes (Fig.~\ref{fig:automata_repr}). 
Initially, the system is in the \textit{IDLE} state.
After activation, the flow is enabled via opening \(V_1\) before any conveying action takes place. 
Subsequently, the pump \(P_1\) is started and the system transitions into continuous operation. 
The system remains in this mode until it is stopped intentionally or interrupted due to a fault, after which it returns to the \textit{IDLE} state.
These operating phases illustrate the temporal behavior of the process, while the symbolic observations used for diagnosis are introduced separately in the Background.

To illustrate how this system can be modeled for diagnosis, we express the dependencies between diagnostic components and observable behavior through simplified implication rules~\cite{reiter1987theory, de1987diagnosing}.
The nominal system behavior is captured by a logic model using two predicates:
$\neg\textit{AB}(c)$, denoting that component $c$ is operating correctly, and \textit{nom}$(\cdot)$, expressing that an observation exhibits nominal behavior.

\begin{equation}
\neg \textit{AB}(P_1) \;\rightarrow\; \textit{nom}(pumping)
\label{eq:pump_nominal_}
\end{equation}
\begin{equation}
\neg \textit{AB}(V_1) \wedge \neg \textit{AB}(P_1) \;\rightarrow\; \textit{nom}(flow\_downstream)
\label{eq:valve_nominal_}
\end{equation}
\begin{equation}
\neg \textit{AB}(M_3) \wedge \neg \textit{AB}(P_1) \;\rightarrow\; \textit{nom}(m3\_measurement)
\label{eq:sensor_nominal_}
\end{equation}

Equations~\eqref{eq:pump_nominal_}--\eqref{eq:sensor_nominal_} define the nominal behavior of the running example.
Eq.~\eqref{eq:pump_nominal_} captures the relation between nominal pump operation and the observed pumping behavior inferred from the available process observations.
Eq.~\eqref{eq:valve_nominal_} specifies the relationship between the pumping operation and the downstream flow under nominal valve behavior. 
Finally, Eq.~\eqref{eq:sensor_nominal_} links the nominal operation of the pump to the expected sensor measurement.

These dependencies become diagnostically relevant when the observed behavior contradicts the nominal system model.
If the measurement of $M_3$ deviates from its expected behavior, the observation is inconsistent with Eq.~\eqref{eq:sensor_nominal_} under the assumption that both $M_3$ and $P_1$ are healthy.
This inconsistency can be resolved by retracting either health assumption, yielding $\{M_3\}$ and $\{P_1\}$ as alternative minimal diagnoses.
Since these diagnoses are based on the specified component dependencies, changes to the system may also require changes to the logical rules.

\begin{figure}[ht]
\centering
\includegraphics[width=0.35\textwidth]{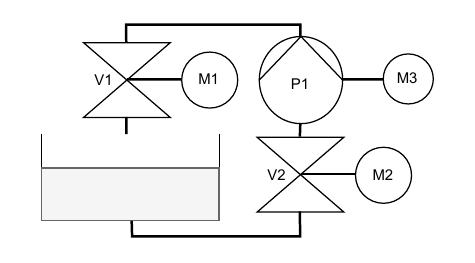}
\caption{Running tank example extended by valve V2.
}
\label{fig:running_example_2}
\end{figure}

To illustrate the manual model maintenance effort, we extend the example by an additional valve \(V_2\) between the tank and the pump (Fig.~\ref{fig:running_example_2}). 

Although the modification is intentionally simple, it affects the previously defined component dependencies \cite{darwiche2000model}.

\begin{equation}
\neg \textit{AB}(P_1) \wedge \neg \textit{AB}(V_2) \;\rightarrow\; \textit{nom}(pumping)
\label{eq:pump_nominal_ext}
\end{equation}
\begin{equation}
\neg \textit{AB}(V_1) \wedge \neg \textit{AB}(V_2) \wedge \neg \textit{AB}(P_1)
\;\rightarrow\;
\textit{nom}(flow\_downstream)
\label{eq:valves_nominal_ext}
\end{equation}
\begin{equation}
\neg \textit{AB}(M_3) \wedge \neg \textit{AB}(V_2) \wedge \neg \textit{AB}(P_1)
\;\rightarrow\;
\textit{nom}(m3\_measurement)
\label{eq:m3_nominal_ext}
\end{equation}

In larger systems with parallel sensing mechanisms, multiple production steps, and complex interactions, even small structural changes can affect numerous diagnostic rules and substantially increase the effort required to maintain a consistent system description.
Therefore, this work addresses the automated learning of diagnosis models from operational time-series data to reduce the manual effort required for their construction and maintenance.

%% file: chapter/3_related_work.tex
\section{Related Work}\label{sec:RelatedWork}

Learning system descriptions for root-cause diagnosis from multivariate time-series data requires methods from several research areas, which we review in the following.

\paragraph{Root-Cause Diagnosis}
Root-cause diagnosis relies on system models that link observations to the components that may explain abnormal behavior \cite{diedrich2018diagnosing}. 
Model-based diagnosis (MBD) addresses this task by retracting component nominality assumptions until the system description becomes consistent with the observations \cite{reiter1987theory, PQ15}. 
This makes the approach suitable for root-cause reasoning, but it depends on an expressive and up-to-date system model.

Fault Detection and Isolation (FDI) approaches identify deviations between nominal and observed behavior, but typically rely on process models, residual generators, fault signatures, or structural relations between measurements and faults \cite{blanke2015introduction}. 
Hybrid FDI methods reduce parts of this effort by combining physical models with machine learning techniques \cite{dash2024bond,jung2018combining}. 
Recent work connects data-driven residual generation with consistency-based diagnosis through grey-box neural-network residual generators learned from fault-free data \cite{mohammadi2025consistency}. 
While this reduces the effort required to obtain residual-based fault indicators, their diagnostic interpretation still relies on structural knowledge relating residuals to fault candidates and system components, which our work aims to learn rather than specify by hand.

Among the diagnostic paradigms discussed above, consistency-based diagnosis with weak-fault models is particularly suitable for our setting \cite{diedrich2025modeling}.
This approach requires only a model of nominal system behavior rather than explicit models of individual fault modes~\cite{reiter1987theory}, making it applicable in domains where labeled fault data are unavailable, incomplete, or costly to obtain~\cite{pill2024challenges}.
However, weak-fault models still presuppose an explicit nominal system description with mappings between observables and diagnostically relevant components, which the present work targets.

\paragraph{Neuro-Symbolic Integration and Knowledge Acquisition}
Learning symbolic diagnostic knowledge from data, instead of specifying it manually, is closely related to neuro-symbolic AI, which combines data-driven learning with symbolic knowledge representation and reasoning \cite{garcez2019neural, hitzler2022neuro}. 
Prior work has investigated the integration of machine learning models with diagnostic reasoning \cite{borges2011learning, jang2023explainable}. 
However, these approaches do not directly address the learning of logical diagnosis models from raw multivariate time-series data, where continuous observations must first be transformed into symbolic states and related to potentially affected components. 

Recent work has also explored the use of large language models to extract existing knowledge for fault diagnosis \cite{zhou2024causalkgpt, chen2024automatic}. 
Such approaches are useful when diagnostic knowledge is available in textual form, but learning symbolic diagnosis models directly from numerical time-series data remains a separate challenge.

Causal discovery methods such as Granger causality~\cite{granger1969investigating}, the PC algorithm~\cite{spirtes2000causation}, and NOTEARS~\cite{zheng2018dags} follow a different approach, aiming to recover relations directly from data.
Related approaches, such as the graph neural network model \cite{deng2021graph}, learn relationships between sensor variables from time-series data.
While these approaches produce structured representations between variables, they do not directly capture the state-dependent component dependencies required for consistency-based diagnosis.
% Their resulting dependency structures do not directly provide the state-dependent component relations needed to construct logical diagnosis rules.
Learning such dependencies requires a suitable symbolic representation of system behavior.

\paragraph{Discretization of Time-Series Data}
The first step towards learning such diagnostic knowledge is to discretize the continuous time-series data into symbolic modes. 
CPS time-series data are continuous, noisy, and high-dimensional, whereas logical diagnosis models require discrete symbolic representations \cite{hitzler2022neuro, bunte2019model}. 
Learning such representations from observed system behavior is therefore not only a clustering task but also a representation learning problem.

Classical clustering methods assign observations to discrete groups based on the original feature space or predefined similarity measures, as in Gaussian mixture models \cite{biernacki2000assessing}. 
In contrast, representation learning methods extract latent features that capture relevant structural dependencies from high-dimensional data \cite{bengio2013representation}. 
Variational autoencoders (VAEs) provide a suitable basis as they learn compact latent representations in an unsupervised manner through a probabilistic encoder--decoder framework \cite{higgins2017beta, kingma2013auto}.
However, since they usually operate with continuous latent variables, they do not directly provide the discrete symbolic states required for logical diagnosis representations.
Discrete representation learning approaches address this limitation.
The Gumbel-Softmax reparameterization enables differentiable learning with categorical latent variables, as used in categorical VAEs \cite{jang2016categorical}, while vector-quantized VAEs learn discrete latent codes through vector quantization \cite{van2017neural}. 
In turn, sequential VAE models such as the Kalman VAE incorporate temporal dynamics into latent representations \cite{fraccaro2017disentangled}.
These approaches address different aspects of symbolic and temporal representation learning, but do not explicitly enforce a topological organization in which neighboring discrete states represent similar system behavior.

The self-organizing map (SOM) \cite{kohonen1982self,kohonen2002self} addresses this limitation by providing a topology-oriented mapping from high-dimensional input data to a discrete low-dimensional grid, such that similar inputs are assigned to neighboring nodes.
The SOM-VAE~\cite{fortuin2018som} builds on this principle by organizing latent states in a topology-oriented discrete map within a variational autoencoder framework.
However, the original SOM-VAE primarily models temporal structure through transitions in the learned discrete state space, rather than explicitly modeling temporal dependencies within input sequences using recurrent layers such as Gated Recurrent Units (GRUs) \cite{chung2014empirical} or Long Short-Term Memory (LSTM) Units \cite{hochreiter1997long}. 
We therefore adopt the SOM-VAE as the discretization model of DeepAutoDiag. 
To add explicit temporal modeling within the input sequences, we extend it with GRU-based recurrent encoders.

\paragraph{Explainability for Discretization Decisions}
The discretization of time-series data into symbols alone is insufficient for diagnosis model learning, as neural discretization models do not explicitly represent the dependencies between symbolic modes and diagnostically relevant components~\cite{de1987diagnosing, reiter1987theory}.
General post-hoc methods such as LIME~\cite{ribeiro2016should}, LRP~\cite{bach2015pixel}, Integrated Gradients~\cite{sundararajan2017axiomatic}, and Occlusion~\cite{zeiler2014visualizing} relate model outputs to important input features, providing a basis for identifying which signals are most relevant to discretization decisions.
However, these methods were primarily developed for static prediction settings and do not explicitly account for temporal dependencies.
Recent work on time-series explainability addresses temporal aspects through the analysis of temporal segments, feature relevance, counterfactual explanations, and higher-level temporal concepts \cite{theissler2022explainable}.

Of particular relevance to dependency extraction are feature attribution methods. 
SHAP~\cite{lundberg2017unified} provides a unified framework for estimating the contributions of input features to model predictions.
Building on this framework, TimeSHAP~\cite{bento2021timeshap} extends feature attribution to sequential models by computing feature-, event-, and cell-level attributions for input sequences.
WindowSHAP~\cite{nayebi2023windowshap} follows a related direction and improves readability and computational efficiency by partitioning time series into temporal windows. 
While TimeSHAP and WindowSHAP explain individual sequential model decisions, diagnosis model learning requires combining signal relevance across representative sequences to derive component dependencies for each symbolic state.

The component dependencies derived from these explanations reflect how strongly individual signals contribute to the learned state assignments.
However, signals with high relevance scores may characterize a particular operating state without exhibiting abnormal behavior when a fault occurs.
Relying solely on model relevance may therefore favor such signals over others that show stronger deviations from nominal behavior.
State-conditioned deviations provide complementary information about whether signals exhibit abnormal behavior within the assigned symbolic state.
DeepAutoDiag therefore combines these deviations with the learned relevance scores to improve component selection for the resulting diagnosis model.

\paragraph{Anomaly Detection and Automata Learning}
Beyond symbolic states and their dependencies, consistency-based diagnosis needs information about the observed behavior to identify inconsistencies with the system description.
Anomaly detection addresses this problem by identifying deviations from normal behavior, for example through residual-based indicators \cite{Li2019-kd}. 
Unsupervised approaches are particularly relevant, as labeled fault examples are often unavailable, incomplete, or costly to obtain. 
Temporal information can improve anomaly detection, as pointwise or fixed-window methods can fail to localize contextual anomalies precisely \cite{lindemann2021survey}.
Recent methods therefore use deep neural networks, particularly recurrent and convolutional sequence models, to model these temporal dependencies and detect anomalies in time-series data~\cite{garg2021evaluation,hochreiter1997long}.
Among these methods, sequential variational autoencoders provide a suitable reconstruction-based approach for learning nominal temporal behavior from time-series windows and identifying deviations through reconstruction errors.
\cite{steude2025data} proposed a subsystem-aware TCN-VAE for diagnosis-driven anomaly detection in CPSs.
By introducing subsystem-specific encoder--decoder structures, the model incorporates structural information into the reconstruction process and enables residual evaluation at different levels of the system.
Other approaches explicitly model dependencies between signals. 
For example, \cite{zhao2020multivariate} use graph attention networks to capture temporal and inter-variable dependencies, combining forecasting and reconstruction for multivariate time-series anomaly detection.

Besides deviations in the measured signals, unexpected transitions between symbolic states can also indicate abnormal system behavior.
These transitions can be checked against a model of expected process behavior.
In this case, automata provide a natural formalism for representing valid and invalid transitions over discrete states \cite{hopcroft2001introduction}. 
For operational time-series data, passive automata learning is particularly relevant, since models are inferred from observed sequences rather than through active queries \cite{mao2016learning}.
Existing work includes state-merging approaches for finite automata~\cite{carrasco1994learning} and extensions to probabilistic, reactive, or timed systems~\cite{sen2004learning, mao2016learning}. 
AALpy supports both non-stochastic and stochastic automata models~\cite{muvskardin2022aalpy}, where stochastic variants are relevant for noisy CPS data and operational variability. 
\textit{Discret2DeepDive}~\cite{moddemann2024extracting} combines residual-based anomaly detection and automata-based transition analysis as complementary symptom sources for consistency-based diagnosis.
Our approach builds on these symptom sources and employs a sequential variational autoencoder for residual generation and a learned automaton for transition monitoring.

\paragraph{Summary and Research Gap}
Previous work has shown that data-driven methods can support different aspects of model-based diagnosis, including the learning of symbolic representations \cite{jang2016categorical,fortuin2018som} and the generation of anomaly symptoms \cite{steude2025data}.
\textit{Discret2DeepDive}~\cite{moddemann2024extracting} further integrates sequential discretization, residual-based anomaly detection and automata-based transition analysis for consistency-based diagnosis.
However, these approaches still depend on heuristic expert knowledge to specify component dependencies, while the learned symbolic states lack an explicit topological organization.
DeepAutoDiag addresses these limitations by learning topologically organized symbolic states from sequential observations and deriving component dependencies from model relevance combined with state-conditioned deviations from nominal behavior.

%% file: chapter/4_background.tex
\section{Background}\label{sec:Background}

Learning a diagnosis model from time-series data requires transforming numerical observations into symbolic representations that can be used for logical reasoning.
These representations must capture the system behavior, relate it to diagnostically relevant components, and provide observations that can identify inconsistencies with nominal behavior.
We therefore introduce the formal concepts required for representing observed signals and symbolic modes, identifying anomalies through residuals and state transitions, and constructing diagnosis models from component dependencies.
The resulting system descriptions serve as the basis for consistency-based diagnosis.

\begin{definition}[System Components and Observed Signals]\label{def:components}
Let $\mathit{COMPS} = \{C_1, C_2, \cdots, C_{|\mathit{COMPS}|}\}$ be a finite set of system components.
Each component $C_i \in \mathit{COMPS}$ is associated with a finite set of observed signals
$\mathcal{V}(C_i) = \{v_1, v_2, \cdots, v_{|\mathcal{V}(C_i)|}\}$,
where each signal $v \in \mathcal{V}(C_i)$ provides an observation related to $C_i$.
The total set of observed signals is denoted as
\[
\mathcal{V} = \bigcup_{C_i \in \mathit{COMPS}} \mathcal{V}(C_i).
\]
The sets $\mathcal{V}(C_i)$ are pairwise disjoint. 
We write $\mathrm{comp}(v) \in \mathit{COMPS}$ for the component that an observed signal $v \in \mathcal{V}$ is associated with.
Components for which $\mathcal{V}(C_i)=\emptyset$ are not directly observable through the available signals.
\end{definition}

In our diagnostic setting, the component abstraction is applied at the signal level.
Each retained input signal is associated with a distinct diagnostic component, whereas physical assemblies or subsystems may comprise several such components.
Consequently, the resulting diagnoses refer to the selected diagnostic components rather than necessarily identifying faults in individual physical devices.
Components without an associated input signal are therefore not included in the automatically constructed diagnosis model.
Given this set of components and their observed signals, we describe the signal values recorded over time as an observation time series. 
Since our reasoning often concerns only a limited time interval or a subset of observed signals, we additionally define its subsequences.

\begin{definition}[Observation Time Series \cite{moddemann2024extracting}]\label{def:observationtimeseries}
Let $T = \{t_1, t_2, \ldots, t_{|T|}\}$ be a finite, totally ordered set of timestamps,
and let $\mathcal{V}$ be the finite set of observed signals as defined in Definition~\ref{def:components}.
The observations for $v_l \in \mathcal{V}$ over $T$ can be represented as an Observation Time Series (OTS).
Formally, we describe an OTS $\mathit{OBS}$ as a matrix
$X \in \mathbb{R}^{|T| \times |\mathcal{V}|}$ such that $x_{k,l}$ denotes the value of signal $v_l$ at timestamp $t_k \in T$.
\end{definition}

\begin{definition}[Observation Time Series Subsequence \cite{moddemann2024extracting}]\label{def:observationtimeseries_subsequence}

Further, let $T_{a,b} = \{t_a,\ldots,t_b\}$ be a time window in $T$ that starts with timestamp $t_a$ s.t. $1 \leq a \leq |T|$ and ends with $t_b$ s.t. $a \leq b \leq |T|$.
Then we can derive an Observation Time Series Subsequence $\mathit{OBS}_{a:b}$ for window
$T_{a,b}$ from the OTS $\mathit{OBS}$ as that part of $X$ containing the data for all time-steps in $T_{a,b}$.
From an OTS subsequence $\mathit{OBS}_{a:b}$, we can derive a partial OTS subsequence
$\mathit{OBS}_{a:b,\mathcal{V}'}$ as the part of $X_{a:b}$ that describes the data for the signal subset
$\mathcal{V}' \subseteq \mathcal{V}$.
\end{definition}

OTS subsequences describe system behavior within specific time windows.
To obtain suitable symbolic representations, discretization assigns each subsequence to an observable mode.
These modes provide a basis for describing nominal behavior and relating it to diagnostically relevant components.

\begin{definition}[Observable Modes \cite{moddemann2024extracting}]\label{def:observablemodes}
Let $S = \{s_1, s_2, \ldots, s_{|S|}\}$ be a finite set of observable modes.
For an observation window $T_w = \{t_k \in T \mid a \leq k \leq b\}$ with the
corresponding observation time series $\textit{OBS}_{a:b}$, let
\[
  d_s(\textit{OBS}_{a:b}; \theta_{d_s})
\]
denote a parameterized discretization function that maps an OTS subsequence
to exactly one mode $s_i \in S$, given the learned parameters $\theta_{d_s}$.
Multiple subsequences may map to the same mode.
For each mode $s_i \in S$, let
\[
  \mathcal{O}_{s_i} = \{\,\textit{OBS}_{a:b} \mid d_s(\textit{OBS}_{a:b}; \theta_{d_s}) = s_i\,\}
\]
denote the set of OTS subsequences assigned to $s_i$.
\end{definition}

The resulting modes capture qualitative patterns of observed system behavior, such as pumping and flow.

\begin{example}
Consider the running example from Sec. \ref{sec:ProblemStatement}.
For illustration, we consider a set $S$ of three distinct observable modes representing different patterns of system behavior.

\[
S = \{pumping, flow\_downstream, m3\_measurement \}.
\]
Considering only components associated with input signals, we define the set of diagnostic components as
\[\mathit{COMPS} = \{ P_1, V_1, M_1, M_3\}. \]
The tank and connecting pipes are therefore excluded from the automatically constructed diagnosis model.
For each component \( C_i \in \mathit{COMPS} \), a Boolean assumption \( \neg \textit{AB}(C_i) \) is introduced, expressing that component \( C_i \) behaves according to its nominal specification. 
The set of all normality assumptions is given by
\[A = \{ \neg \textit{AB}(P_1), \neg \textit{AB}(V_1), \neg \textit{AB}(M_1), \neg \textit{AB}(M_3)\}.\]
\end{example}

Deviations from nominal behavior can be assessed by comparing the observed signal values with their reconstructed values.
The resulting reconstruction error is aggregated over all observed signals and time steps within the observation window to obtain the global residual.

\begin{definition}[Residual]\label{def:residual}
Given an OTS subsequence as in Def.~\ref{def:observationtimeseries_subsequence}, let $\mathit{OBS}_{a:b}$ denote the observed values over the observation window $T_w=\{t_a,\ldots,t_b\}$ and the observed signal set $\mathcal{V}$.
Furthermore, let $X_{k,l}$ and $\widehat{X}_{k,l}$ denote the observed and reconstructed values, respectively, at time step $k\in\{a,\ldots,b\}$ for signal $v_l\in\mathcal{V}$.
The residual over this observation window is defined as
\[
\delta(\mathit{OBS}_{a:b})
=
\frac{1}{|T_w|\,|\mathcal{V}|}
\sum_{k=a}^{b}
\sum_{l=1}^{|\mathcal{V}|}
\left(
X_{k,l}-\widehat{X}_{k,l}
\right)^2,
\]
where $|T_w|=b-a+1$ and $|\mathcal{V}|>0$.
\end{definition}

The residual defined above is a continuous quantity, while consistency-based diagnosis operates on Boolean propositions. 
To bridge this gap, we discretize the residual using a threshold. 
This yields a binary residual mode that indicates nominal or anomalous behavior and serves as a symbolic observation for checking consistency with the diagnosis model.

\begin{definition}[Discretization of Residuals~\cite{diedrich2018diagnosing}]
\label{def:residual_discretization}
Let $\mathcal{R}=\{0,1\}$ be the finite set of residual modes $r$, where $0$ denotes nominal residual behavior and $1$ denotes anomalous residual behavior.
Given a residual $\delta(\mathit{OBS}_{a:b})\in\mathbb{R}_{\geq 0}$ (Def.~\ref{def:residual}) and a threshold $\tau\in\mathbb{R}_{\geq 0}$, the residual discretization function is defined as
\[
r = d_r\!\left(\delta(\mathrm{OBS}_{a:b}),\tau\right) =
\begin{cases}
0, & \text{if } \delta(\mathrm{OBS}_{a:b})\leq\tau,\\
1, & \text{otherwise}.
\end{cases}
\]

The corresponding logical nominality predicate is defined by
\[
\mathit{nom}(r) \Longleftrightarrow r=0.
\]

Accordingly, $r=1$ represents an anomalous residual observation, i.e., $\neg\mathit{nom}(r)$.
\end{definition}
This binary residual mode is distinct from the state-conditioned signal deviations used later for weighting component relevance during dependency extraction.

Residual-based anomaly detection identifies deviations in signal values, whereas unexpected transitions between symbolic states provide a complementary source of anomaly information.
These two symptom sources reflect the continuous and discrete dynamics of hybrid systems such as CPSs~\cite{mcilraith2000hybrid}.
Probabilistic automata can be learned from nominal symbolic sequences to represent expected transitions~\cite{mao2016learning}, and transitions not represented in the learned model can then be treated as anomalous.
Following \textit{Discret2DeepDive}~\cite{moddemann2024extracting}, transition validity is used as an additional anomaly symptom for consistency-based diagnosis.

\begin{definition}[Probabilistic Automaton]\label{def:automaton}
Let $S$ be the finite set of observable modes from
Definition~\ref{def:observablemodes}.
The probabilistic automaton learned from the nominal symbolic sequence is
defined as
\[
\mathcal{A}
=
\langle Q,q_0,\Pi,L\rangle,
\]
where
\begin{itemize}
    \item $Q$ is the finite set of internal automaton states,
    \item $q_0\in Q$ is the initial state,
    \item $\Pi: Q\times Q\rightarrow[0,1]$ denotes the transition probability function between automaton states, with $\sum_{q'\in Q}\Pi(q,q')=1$ for each $q\in Q$, and
    \item $L:Q\rightarrow S$ maps each internal automaton state to its
          observable mode label.
\end{itemize}
Multiple automaton states may share the same observable mode label while representing different transition histories.
\end{definition}

\begin{definition}[Transition Validity]\label{def:transitionvalidity}
Let $\mathcal{A}=\langle Q,q_0,\Pi,L\rangle$ be the learned probabilistic
automaton.
For diagnosis, its internal transitions are projected onto observable mode
pairs through
\begin{equation}\label{eq:projected_automaton_edges}
E_{\mathcal{A}}
=
\left\{
\bigl(L(q),L(q')\bigr)
\;\middle|\;
q,q'\in Q,\;
\Pi(q,q')>0
\right\}
\subseteq S\times S .
\end{equation}

For an observable mode $s\in S$, the corresponding set of projected
successors is
\begin{equation}\label{eq:projected_successors}
\operatorname{ProjectedSuccessors}(\mathcal{A},s)
=
\left\{
s'\in S
\;\middle|\;
(s,s')\in E_{\mathcal{A}}
\right\}.
\end{equation}

The transition-validity function is then defined as
\[
\rho_{\mathrm{valid}}(s,s')
=
\begin{cases}
1, & \text{if } (s,s')\in E_{\mathcal{A}},\\
0, & \text{otherwise}.
\end{cases}
\]

Thus, $\rho_{\mathrm{valid}}$ operates on observable mode pairs without
assuming a one-to-one correspondence between observable modes and internal
automaton states.
This projection abstracts from the internal state history and considers a transition valid if it is supported by at least one transition in the learned automaton.
Therefore, within a diagnosis window, a mode's transition-validity condition is nominal unless an invalid outgoing transition is observed.
\end{definition}

Implementing the weak-fault approach, the system description is formulated as a logical rule structure over observable modes and component-health assumptions.
The component dependencies required for these rules are not assumed to be known beforehand but are derived from the learned discretization model, as described in Sec.~\ref{sec:methodology}.

\begin{definition}[System Description $\mathit{SD}$]
\label{def:systemdescription}
Let $S$ be the finite set of observable modes from Def.~\ref{def:observablemodes}.
The learned system description $\mathit{SD}$ specifies the logical rule structure associated with the observable modes.

For the OTS subsequence $\mathit{OBS}_{a:b}$, the learned rule structure is instantiated as
\[
\mathit{SD}_{a:b}
=
\left\{
s_i \rightarrow
\left(
h_i(\mathit{OBS}_{a:b})
\rightarrow
\left(
\mathit{nom}(r)
\wedge
\mathit{nom}\bigl(\rho_{\mathrm{valid}}(s_i,\cdot)\bigr)
\right)
\right)
\;\middle|\;
s_i\in S_{a:b}
\right\},
\]
where $r$ is the residual symptom from Def.~\ref{def:residual_discretization} and $\rho_{\mathrm{valid}}(s_i,\cdot)$ is the transition-validity check from Def.~\ref{def:transitionvalidity}.
\end{definition}

These modes are not to be mistaken for strong fault model diagnosis~\cite{PQ13}, in which the Boolean \textit{AB} predicate is replaced by a multi-valued selector that distinguishes between fault modes such as \textit{stuck-at} faults, rather than merely indicating that a component is abnormal \cite{struss1989physical}.
The observable modes considered here describe system-level functionality, such as whether the pump is running or the valve is open, rather than the specific nature of any fault.

\begin{example}
Consider a diagnosis window $\mathit{OBS}_{a:b}$ from the running example in Sec.~\ref{sec:ProblemStatement} in which the observable mode $m3\_measurement$ occurs.
For this mode and window, the diagnostically relevant components may be
\[
C_{m3\_measurement}(\mathit{OBS}_{a:b})=\{M_3,P_1\}.
\]

For the observable mode $m3\_measurement$, this results in the rule
\[
m3\_measurement
\rightarrow
\left(
\left(
\neg\mathit{AB}(P_1)
\wedge
\neg\mathit{AB}(M_3)
\right)
\rightarrow
\left(
\mathit{nom}(r)
\wedge
\mathit{nom}\bigl(\rho_{\mathrm{valid}}(m3\_measurement,\cdot)\bigr)
\right)
\right).
\]
The remaining observable modes can be instantiated analogously.
\end{example}

Given such a system description, the corresponding diagnostic problem can be defined as follows. 
For a diagnosis window $\mathit{OBS}_{a:b}$, let $\mathit{SYMOBS}_{a:b}$ denote the set of symbolic observations.
It comprises the observable mode information, the binary residual mode, and the transition-validity information.
These observations specify the truth values of the corresponding logical predicates, which are checked for consistency with the system description.

\begin{definition}[Diagnostic Problem]\label{def:diagsys}
A diagnostic problem is defined as a three-tuple $(\mathit{SD},\mathit{COMPS},\mathit{SYMOBS})$, consisting of the system description $\mathit{SD}$ formulated in predicate logic, the set of components $\mathit{COMPS}$, and the symbolic observations $\mathit{SYMOBS}$ used for diagnostic reasoning.
For a diagnosis window $\mathit{OBS}_{a:b}$, the corresponding diagnostic problem is instantiated as $(\mathit{SD}_{a:b},\mathit{COMPS},\mathit{SYMOBS}_{a:b})$.
\end{definition}

The diagnostic problem therefore requires checking whether the symbolic observations are consistent with the system description under the assumed component health conditions.
An anomalous residual or an unexpected mode transition may lead to an inconsistency under these assumptions.
To resolve such inconsistencies, diagnosis identifies the components that may be responsible for the observed abnormal behavior.

\begin{definition}[Diagnosis \cite{reiter1987theory, de1987diagnosing}]
\label{def:diagnosis}
Given a diagnostic problem $(\mathit{SD}_{a:b},\mathit{COMPS},\mathit{SYMOBS}_{a:b})$, a diagnosis is a subset-minimal set $\Delta\subseteq\mathit{COMPS}$ such that
\[ \mathit{SD}_{a:b} \cup \mathit{SYMOBS}_{a:b} \cup \left\{ \neg\mathit{AB}(c) \mid c\in\mathit{COMPS}\setminus\Delta \right\}
\]
is satisfiable.
\end{definition}

A diagnosis thus identifies which components must be regarded as potentially abnormal with respect to the symbolic observations.
To make the resulting system status explicit, the diagnosis can be represented as a Boolean health state assignment over all components.
\begin{definition}[Health State Assignment \cite{moddemann2024extracting}]
    A diagnosis $\Delta$ as defined in Def.~\ref{def:diagnosis} can be represented by the Boolean health state assignment $D(\Delta)=\bigwedge_{c \in \textit{COMPS} \setminus \Delta} \neg AB(c) \wedge \bigwedge_{c \in \Delta} \textit{AB}(c)$.   
\end{definition}

Since several subset-minimal diagnoses may exist, a common criterion for prioritizing them is to prefer those that assume the fewest faulty components.

\begin{definition}[Minimum Cardinality Diagnosis \cite{diedrich2018SMT}]
	A minimum cardinality diagnosis is a diagnosis $\Delta' $, such that $ |\Delta' | \leq |\Delta|$ for any other diagnosis $\Delta$.
\end{definition}

\begin{example}
In the running example, assume that an inconsistency occurs for a diagnosis window in which the component set associated with $m3\_measurement$ is $\{M_3,P_1\}$.
If no other diagnostic constraints are violated, the resulting subset-minimal diagnoses are
\[
\Delta'_1 = \{P_1\}, \qquad \Delta'_2 = \{M_3\},
\]
each indicating a component that cannot be assumed to behave nominally.
\end{example}

%% file: chapter/5_method.tex
\section{DeepAutoDiag -- Methodology for the Automated Learning of Diagnosis Models}\label{sec:methodology}

We propose \textit{DeepAutoDiag}, a methodology that automates the construction of logical diagnosis models from multivariate time-series data by learning symbolic system states and their diagnostically relevant component dependencies.
It builds on \textit{Discret2DeepDive}~\cite{moddemann2024extracting}, which combines sequential discretization, anomaly detection, and consistency-based reasoning to support diagnosis model learning.
Although the existing discretization approach captures temporal behavior, its symbolic states are not explicitly organized according to their similarity, limiting the structural information available for subsequent diagnosis model learning.
Moreover, the component dependencies required for logical diagnosis rules are still specified using heuristic domain knowledge rather than being learned from the discretization model.
\textit{DeepAutoDiag} therefore extends sequential discretization with a topology-oriented SOM-VAE to address RQ1 and introduces explainability-based dependency extraction that combines model relevance with state-conditioned deviations from nominal behavior to address RQ2.
Table~\ref{tab:discret2deepdive_deepautodiag} summarizes these extensions.

\begin{table}[ht]
\centering
\small
\caption{
Comparison of \textit{Discret2DeepDive} and \textit{DeepAutoDiag}, highlighting our methodological extensions.
Bold entries indicate the two main contributions, while majority voting represents a supporting extension to the discretization process.
}
\label{tab:discret2deepdive_deepautodiag}
\begin{tabular}{p{0.20\textwidth}p{0.32\textwidth}p{0.40\textwidth}}
\hline
\textbf{Task} & \textbf{Discret2DeepDive \cite{moddemann2024extracting}} & \textbf{DeepAutoDiag} \\
\hline
Discretization & Sequential CatVAE states & \textbf{Topology-oriented SOM-VAE states} \\
Window aggregation & Limited handling of overlapping discretization assignments & Majority voting over window assignments\\
Component dependencies & Manually specified / heuristic & \textbf{Residual-aware XAI dependency extraction} \\ 
\hline
\end{tabular}
\end{table}

The symbolic states and component dependencies provide the basis for constructing logical diagnosis rules.
These rules relate the expected behavior of the system to the health assumptions of its diagnostically relevant components (Def.~\ref{def:systemdescription}).
To perform root-cause diagnosis, deviations from nominal behavior must also be identified.
Residual-based anomaly detection and automata-based transition analysis provide the corresponding diagnostic symptoms.
By combining these symptoms with the logical rules, the diagnosis procedure can identify inconsistencies under nominal component assumptions and derive diagnosis candidates.

\begin{figure}[ht]
\centering
\includegraphics[width=1\textwidth]{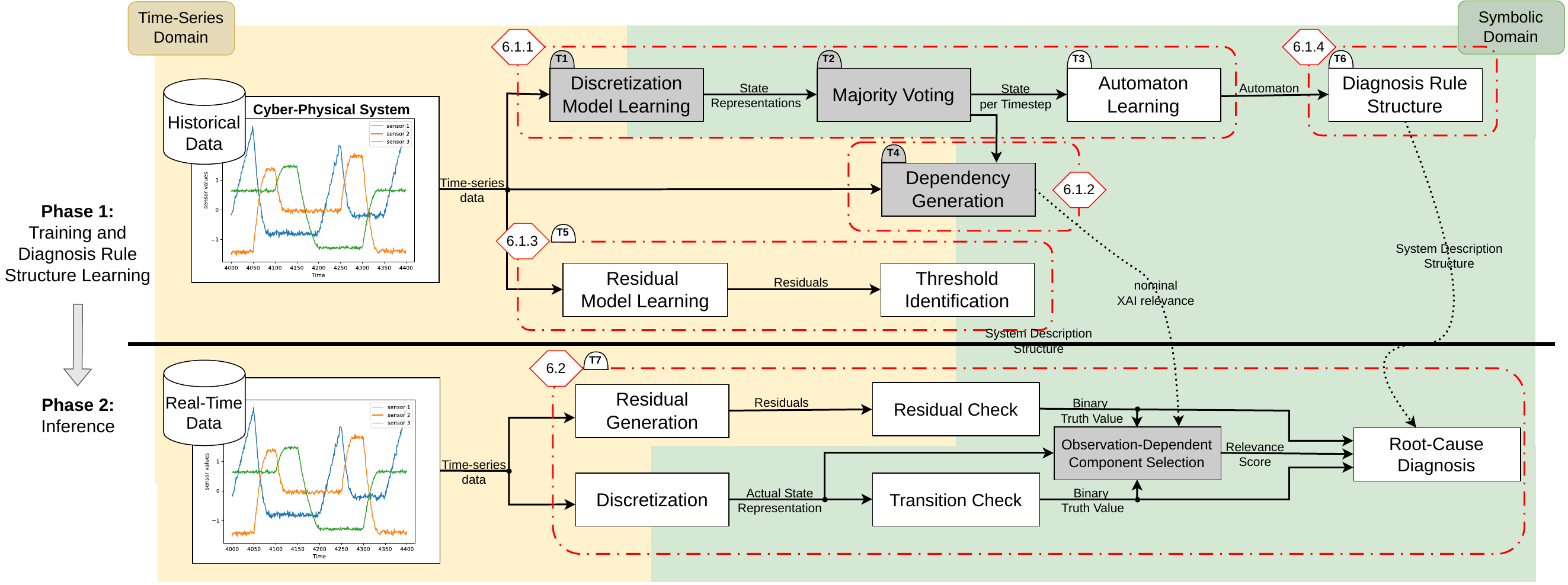}
\caption{Workflow of \textit{DeepAutoDiag}.
Phase~1 constructs symbolic state representations, transition models, residual-based anomaly models, and the logical diagnosis rule structure from historical time-series data, while Phase~2 uses these artifacts and operational observations to identify diagnostic symptoms, select diagnostically relevant components, and compute diagnoses.
Yellow and green regions denote the numerical time-series and symbolic reasoning domains, respectively.
Task numbers T1--T7 identify the processing steps, while grey boxes highlight the two main methodological contributions and the supporting majority-voting extension.}
\label{fig:methodology_finalautodiag}
\end{figure}

\textit{DeepAutoDiag} combines these elements in a two-phase workflow, illustrated in Fig.~\ref{fig:methodology_finalautodiag} and summarized in Alg.~\ref{alg:deepautodiag}.
Phase~1 learns the required models and constructs the logical rule structure through Tasks~T1--T6, while Phase~2 uses operational observations to instantiate this structure and compute the diagnoses in Task~T7.

\algnewcommand\algorithmicforeach{\textbf{for each}}
\algdef{S}[FOR]{ForEach}[1]{\algorithmicforeach\ #1\ \algorithmicdo}
 \begin{algorithm}[H]
\caption{\textit{DeepAutoDiag}}\label{alg:deepautodiag}
\begin{algorithmic}[]

\renewcommand{\algorithmicrequire}{\textbf{Input:}}
\renewcommand{\algorithmicensure}{\textbf{Output:}}

\Require Historical time-series data $\mathit{X}_{Hist}$,
         operational time-series data $\mathit{X}_{Real}$,
         window length $|T_w|$,
         SOM grid size $H \times W$,
         number of representative windows $n$,
         rule length $\ell$

\Ensure Diagnosis results $\Delta$

\State \textbf{// Phase 1: Training and construction of the diagnosis rule structure}

\State $\mathcal{A}, model_{\mathrm{disc}}, k(x), \hat{S},
       \hat{S}_{seq}, \mathcal{X}
       \gets
       \textit{DiscAutoLearn}
       (\mathit{X}_{Hist}, |T_w|, H, W)$
       \Comment{T1--T3, Sec.~\ref{sec:T1T3}}
\State $\mathcal{I}_{\hat{S}},\mathcal{H}_{\hat{S}}
       \gets
       \textit{DiscExplain}
       (\mathcal{X},
       model_{\mathrm{disc}},
       k(x),
       \hat{S},
       \hat{S}_{seq},
       n)$
       \Comment{T4, Sec.~\ref{sec:T4}}
\State $model_{\mathrm{res}}, \tau
       \gets
       \textit{ResGen}(\mathcal{X})$
       \Comment{T5, Sec.~\ref{sec:T5}}
\State $\mathit{SD}
       \gets
       \textit{UnionDiag}(\hat{S}, \mathcal{A})$
       \Comment{T6, Sec.~\ref{sec:T6}}
\State \textbf{// Phase 2: Observation-dependent instantiation and inference}
\State $\Delta \gets \emptyset$
\State $\hat{S}_{\mathrm{Real}}\gets\textit{DiscretizeAndAggregate}(model_{\mathrm{disc}},\mathit{X}_{Real})$ \Comment{Task~T1--T2, mode sequence for operational data}
\ForEach{diagnosis window $\mathit{OBS}_{a:b}$ extracted from $\mathit{X}_{Real}$} 

\State $\Delta_{a:b}
\gets
\textit{ComputeDeepDiag}
(\mathit{OBS}_{a:b},
model_{\mathrm{res}},
\mathcal{I}_{\hat{S}},
\mathcal{H}_{\hat{S}},
\mathcal{A},
\tau,
\ell,
\mathit{SD},
\hat{S}_{\mathrm{Real}})$
\Comment{T7, Sec.~\ref{sec:T7}}
\State $\Delta \gets \Delta \cup \Delta_{a:b}$
\EndFor
\State \textbf{return} $\Delta$
\end{algorithmic}
\end{algorithm}

\subsection{Phase 1: Training and Construction of the Logical Diagnosis Rule Structure}\label{subsec:phase1}

Phase~1 takes historical time-series data as input and constructs the artifacts required for consistency-based diagnosis.
The discretization model learns symbolic modes from sequential observations, which are then used to construct a probabilistic automaton representing nominal state transitions.
Using the learned symbolic modes, we determine mode-specific relevance scores through explainability analysis and derive nominal reference values for the subsequent identification of component dependencies.
In parallel, a residual model is trained to detect deviations from nominal behavior during inference.
The resulting models and relevance information form the basis for the logical diagnosis rule structure, which is instantiated using operational observations in Phase~2.

\subsubsection{DiscAutoLearn -- Symbolic Mode Learning, Mode Aggregation, and Transition Modeling (Tasks T1--T3)}\label{sec:T1T3}

Logical diagnosis requires a symbolic representation of the observed system behavior.
To obtain such a representation, \textit{DiscAutoLearn} (Alg.~\ref{alg:DiscAutoLearn}) learns observable modes from temporal windows, aggregates mode assignments from overlapping windows, and constructs a probabilistic automaton from the resulting symbolic sequence.

\begin{algorithm}[ht]
\caption{\textit{DiscAutoLearn} -- Symbolic Mode Learning and Automaton
         Learning}\label{alg:DiscAutoLearn}
\begin{algorithmic}[1]
\renewcommand{\algorithmicrequire}{\textbf{Input:}}
\renewcommand{\algorithmicensure}{\textbf{Output:}}
\Require Historical time-series data $\mathit{X}_{Hist}$, window length $|T_w|$,
         SOM grid size $H \times W$
\Ensure  Automaton $\mathcal{A}$, discretization model $model_{\mathrm{disc}}$,
         BMU function $k(x)$, unique modes $\hat{S}$,
         symbolic sequence $\hat{S}_{seq}$, windowed observations $\mathcal{X}$
 
\State $\mathcal{X} \gets \textit{MakeWindows}(\mathit{X}_{Hist}, |T_w|)$
       \Comment{Def.~\ref{def:observationtimeseries_subsequence}}
\State $model_{\mathrm{disc}} \gets \textit{TrainSeqSOMVAE}(\mathcal{X}, H, W)$
       \Comment{Task T1, optimize Eq.~\ref{eq:som_overall_loss}}
\State $k(x) \gets \textit{DiscretizeWindows}(model_{\mathrm{disc}}, \mathcal{X})$
       \Comment{BMU via Eq.~\ref{eq:state_assignment}}
\State $S(x) \gets \textit{ToSymbol}(k(x))$
       \Comment{Converting $k$ into a string-type state identifier}
\State $\hat{S}_{\mathrm{seq}} \gets
       \textit{MajorityVoteAggregation}(S(x),\mathcal{X})$
       \Comment{Task~T2, Eqs.~\ref{eq:votesMajorityVoting}--\ref{eq:finalStateAssignment}}

\State $\hat{S} \gets
       \{s_i \in S \mid \exists\,t:\hat{s}_t=s_i\}$
       \Comment{computation of unique modes}

\State $\mathcal{A} \gets
       \textit{LearnAutomaton}(\hat{S}_{\mathrm{seq}})$
       \Comment{Task~T3, automata learning with AALpy~\cite{muvskardin2022aalpy}}
\State \textbf{return} $\mathcal{A}, model_{\mathrm{disc}}, k(x), \hat{S},
       \hat{S}_{seq}, \mathcal{X}$
\end{algorithmic}
\end{algorithm}

\begin{figure}[ht]
\centering
\includegraphics[width=0.9\textwidth]{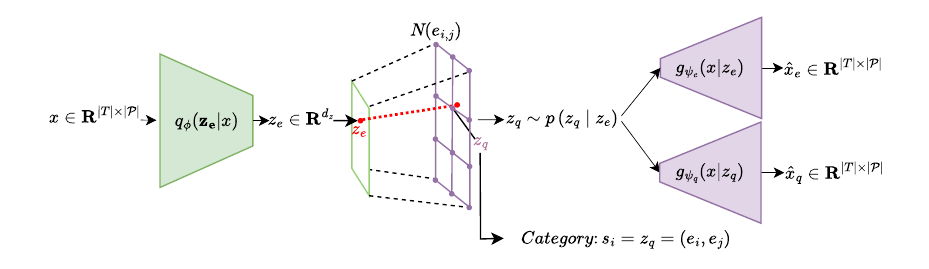}
\caption{SOM-VAE architecture for time-series discretization.
The GRU-based encoder maps an observation window to a continuous latent representation $z_e$, which is quantized by selecting its nearest SOM codebook vector $z_q$.
The corresponding SOM node defines the observable mode, while two decoders reconstruct the same input window from $z_e$ and $z_q$, resulting in $\hat{x}_e$ and $\hat{x}_q$.
}
\label{fig:somvae_architecture}
\end{figure}

\paragraph{T1 -- Symbolic state learning}
The construction of logical diagnosis models requires a symbolic representation of the observed system behavior.
In \textit{DeepAutoDiag}, this representation is obtained by learning observable modes $S$ (Def.~\ref{def:observablemodes}) from time-series windows $\mathcal{X}$ (Def.~\ref{def:observationtimeseries_subsequence}) using, e.g., discretization approaches.
However, the discretizations should not only distinguish operating modes but also preserve similarities between their representations.
In \textit{Discret2DeepDive} \cite{moddemann2024extracting}, the categorical discretization captures temporal behavior but does not explicitly preserve these relationships.
To address this limitation, we employ a SOM-VAE to organize the discrete representations on a two-dimensional Self-Organizing Map (Fig.~\ref{fig:somvae_architecture}).
The SOM-VAE is extended with Gated Recurrent Unit (GRU) layers~\cite{chung2014empirical} to account for temporal dependencies within the observation windows.

Formally, let $x \in \mathbb{R}^{|T_w| \times |\mathcal{V}|}$ denote the fixed-length time-series window.
The GRU-based encoder $q_\phi$ maps the input sequence to a continuous latent representation 
\[
z_e(x) = q_\phi(x) \in \mathbb{R}^{d_z}.
\]
To obtain a discrete representation, the continuous embedding $z_e$ is quantized using a SOM codebook.
The codebook consists of a two-dimensional grid of size $H \times W$, with each node $(i,j)$ associated with an embedding vector $\mathbf{e}_{ij} \in \mathbb{R}^{d_z}$.
The resulting codebook is defined as
\[
E = (\mathbf{e}_{ij})_{i=1,\dots,H; j=1,\dots,W} \in \mathbb{R}^{H \times W \times d_z}.
\]

For each input window, the best matching unit (BMU) is selected as the SOM node whose embedding is closest to $z_e(x)$ in terms of squared Euclidean distance (Alg.~\ref{alg:DiscAutoLearn}, line~3)
\begin{equation}\label{eq:state_assignment}
k(x) = \arg\min_{i,j}  \lVert z_e(x) - \mathbf{e}_{ij} \rVert^2 .
\end{equation}
Each SOM node is associated with an observable mode in $S$, so that the BMU index $k(x)$ determines the symbolic mode $S(x)$ assigned to window $x$.
The selected node's embedding vector provides the quantized latent representation
\[
z_q(x) = \mathbf{e}_{k(x)} \in \mathbb{R}^{d_z}.
\]

The continuous and quantized representations are passed through separate reconstruction paths, yielding $\hat{x}_e$ and $\hat{x}_q$, respectively.
Both paths encourage the continuous and the discrete representations to capture information about the input window.
The corresponding reconstruction loss is defined as
\[
\mathcal{L}_{\mathrm{rec}} = \lVert x-\hat{x}_q \rVert^2 + \lVert x-\hat{x}_e \rVert^2
\]

However, reconstruction accuracy alone does not ensure that the continuous encoder outputs are close to their assigned codebook vectors.
To account for this, the commitment loss introduced by \cite{fortuin2018som} penalizes the distance between $z_e$ and $z_q$ as follows:
\begin{equation}\label{eq:commit_loss}
  \mathcal{L}_{\mathrm{commit}} = \lVert z_e - z_q \rVert^2.
\end{equation}
While the commitment loss considers only the assigned codebook vector, the SOM loss additionally considers neighboring nodes to maintain the topological organization of the codebook.
Let $\mathcal{N}(k(x))$ denote the set of neighboring nodes of the BMU $k(x)$.
The SOM loss is then defined as
\[
\mathcal{L}_{\mathrm{SOM}} =
\frac{1}{|\mathcal{N}(k(x))|}
\sum_{n \in \mathcal{N}(k(x))}
\| z_e(x) - \mathbf{e}_n \|^2.
\]

The reconstruction, commitment, and SOM losses operate on individual observation windows.
To additionally account for temporal relationships between windows, we apply the transition-based loss terms of \cite{fortuin2018som}.
Let $k(x_{t-1})$ and $k(x_t)$ denote the BMU indices assigned to consecutive windows.
During training, we maintain an empirical transition probability estimate $\hat\rho$ over SOM grid positions, updated online from the sequence of BMU assignments observed so far. 
Unlike the probabilistic automaton $\mathcal{A}$ learned in Task~T3, $\hat{\rho}$ is used only during SOM-VAE training.
Therefore, the transition probability loss $\mathcal{L}_{\mathrm{prob}}$ penalizes unlikely transitions between consecutive node assignments under $\hat\rho$:
\begin{equation}\label{eq:prob_loss}
\mathcal{L}_{\mathrm{prob}} =
-\,\mathbb{E}\bigl[\log\bigl(\hat\rho(k(x_{t-1}), k(x_t)) \bigr)\bigr].
\end{equation}
The smoothness loss $\mathcal{L}_{z\text{-prob}}$ penalizes the squared distance between the encoder output $z_e(x_t)$ and the SOM embeddings, weighted by the transition probabilities from the preceding BMU assignment:
\begin{equation}\label{eq:zprob_loss}
\mathcal{L}_{z\text{-prob}} =
\mathbb{E}\!\left[
\sum_{i,j} \hat\rho\bigl(k(x_{t-1}),\, (i,j)\bigr) \cdot 
\| z_e(x_t) - \mathbf{e}_{ij} \|^2
\right],
\end{equation}
where the expectation is taken over consecutive window pairs 
$(x_{t-1}, x_t)$.

Accordingly, a composite loss function $\mathcal{L}$ is defined, following the formulation of \cite{fortuin2018som}:
\begin{equation}\label{eq:som_overall_loss}
\mathcal{L}
=
\mathcal{L}_{\mathrm{rec}}
+
\alpha \mathcal{L}_{\mathrm{commit}}
+
\beta \mathcal{L}_{\mathrm{SOM}}
+
\gamma \mathcal{L}_{\mathrm{prob}}
+
\lambda_z \mathcal{L}_{z\text{-prob}},
\end{equation}
where $\alpha$, $\beta$, $\gamma$, and $\lambda_z$ weight the commitment loss, the SOM regularization, the transition-probability loss, and the smoothness loss, respectively.
After training, each window is assigned to one BMU, whose index is converted into a symbolic identifier, i.e. an observable mode $s_i \in S$.

\paragraph{T2 -- State aggregation by majority voting}
The discretization in T1 assigns one mode to each observation window.
Since these windows overlap, several mode assignments may correspond to the same time index.
These assignments may differ, particularly near transitions between modes.
To obtain a consistent symbolic sequence, \textit{DeepAutoDiag} uses majority voting to select, at each time index, the mode supported by the largest number of covering windows.

Let $\mathcal{W}(t)$ denote the set of windows covering time index $t$, and let  $S(x_j)$ denote the symbolic mode assigned to window $x_j$ from its BMU (Eq.~\ref{eq:state_assignment}).
The vote count for state $s_i$ at time $t$ is defined as
\begin{equation}\label{eq:votesMajorityVoting}
  \mathrm{votes}_t(s_i)
  =
  \sum_{x_j \in \mathcal{W}(t)}
  \mathbf{1}\bigl(S(x_j) = s_i\bigr),
\end{equation}
where $\mathbf{1}(\cdot)$ is the indicator function.
The mode with the highest vote count is assigned to time index $t$ (Alg.~\ref{alg:DiscAutoLearn}):
\begin{equation}\label{eq:finalStateAssignment}
\hat{s}_t
=
\arg\max_{s_i \in S}
\mathrm{votes}_t(s_i).
\end{equation}

The resulting symbolic sequence $\hat{S}_{\mathrm{seq}}$ assigns to each time index $t$ a mode $\hat{s}_t \in \hat{S}$, where $\hat{S} \subseteq S$ denotes the set of modes that occur in the aggregated training sequence (Alg.~\ref{alg:DiscAutoLearn}, line~6). 
This sequence provides a time-aligned representation of system behavior and is used for both transition modeling and dependency extraction.
During inference, the same aggregation procedure is applied to operational data, ensuring consistency between the mode sequences used for automaton learning and diagnostic inference.

\paragraph{T3 -- Transition modeling by automata learning}
The aggregated symbolic sequence from T2 provides the basis for learning nominal state transitions.
We learn a probabilistic automaton using ALERGIA as implemented in AALpy~\cite{muvskardin2022aalpy}.
The learned automaton $\mathcal{A}$ contains internal, history-dependent
states $Q$ that are labeled by observable modes through $L:Q\rightarrow S$.
Thus, multiple automaton states may share the same observable mode label.
For diagnosis, positive-probability transitions between internal automaton
states are projected onto observable mode pairs according to
Def.~\ref{def:transitionvalidity}.
During inference, this projected model is used to identify invalid mode transitions, which provide additional anomaly symptoms for diagnosis.

\subsubsection{DiscExplain -- Component Dependency Extraction via Model Explainability (Task T4)}\label{sec:T4}

The symbolic modes obtained through \textit{DiscAutoLearn} (Sec. \ref{sec:T1T3}) describe the system behavior but do not indicate which components are relevant to each mode.
Identifying these dependencies is necessary to relate the observed behavior to component health assumptions in the logical diagnosis rules.
For this purpose, we introduce \emph{DiscExplain} (Alg.~\ref{alg:DiscExplain}), which uses explainability methods to estimate the relevance of individual signals for each observable mode.
The relevance scores are computed from representative nominal windows and combined with state-conditioned signal deviations during inference.

\begin{algorithm}[h] \caption{\textit{DiscExplain} -- Mode-Specific Relevance and Reference Learning} \label{alg:DiscExplain}
\begin{algorithmic}[1]
\renewcommand{\algorithmicrequire}{\textbf{Input:}}
\renewcommand{\algorithmicensure}{\textbf{Output:}}

\Require Windowed observations $\mathcal{X}$,
         discretization model $\mathit{model}_{\mathrm{disc}}$,
         BMU function $k(x)$,
         unique modes $\hat{S}$,
         symbolic sequence $\hat{S}_{\mathrm{seq}}$,
         number of representative windows $n$
\Ensure Mode-specific relevance scores $\mathcal{I}_{\hat{S}}$,
        nominal state references $\mathcal{H}_{\hat{S}}$

\State $\mathcal{I}_{\hat{S}},\mathcal{H}_{\hat{S}}\gets\emptyset$
\State $\bar{\mathbf{x}}_{\mathrm{ref}} \gets \textit{AverageEventReference}(\mathcal{X})$ \Comment{common TimeSHAP reference from nominal data}
\ForEach{mode $s_i\in\hat{S}$}
    \State $\mathcal{X}_{s_i} \gets \{x_j\in\mathcal{X} \mid S(x_j)=s_i \wedge \bar{s}(x_j)=s_i\}$ \Comment{majority-consistent windows, Eq.~\ref{eq:stableData}}
    \State $\mathit{purity} \gets \textit{WindowPurity}(\hat{S}_{\mathrm{seq}},\mathcal{X}_{s_i})$ \Comment{window purity, Eq.~\ref{eq:purity}}
    \State $\mathcal{X}_{s_i}^{(n)} \gets \textit{GetTopN}(\mathit{purity},n)$ \Comment{representative windows, Eq.~\ref{eq:getopnPurities}}
    \State $f_{s_i} \gets \textit{ConfidenceScore}(\mathit{model}_{\mathrm{disc}},s_i)$ \Comment{fixed attribution target, Eq.~\ref{eq:confidence_score}}
    \ForEach{$x\in\mathcal{X}_{s_i}^{(n)}$}
        \State $w^{(s_i)}(x) \gets \textit{TimeSHAP}(f_{s_i},x,\bar{\mathbf{x}}_{\mathrm{ref}})$ \Comment{signal-level TimeSHAP attribution}
    \EndFor
    \ForEach{signal $v\in\mathcal{V}$}
        \State $I(s_i,v) \gets \textit{MeanAbsoluteAttribution}(s_i,v)$ \Comment{Eq.~\ref{eq:mean_abs_attribution}}
        \State $\widetilde{I}(s_i,v) \gets \textit{NormalizeRelevance}(I(s_i,v))$ \Comment{Eq.~\ref{eq:normalized_relevance}}
        \State $H(s_i,v) \gets \textit{NominalStateReference}(\mathcal{X}_{s_i},v)$ \Comment{Eqs.~\ref{eq:state_reference_center}--\ref{eq:state_reference_width}}
    \EndFor
    \State $\mathcal{I}_{\hat{S}} \gets \mathcal{I}_{\hat{S}} \cup \{\widetilde{I}(s_i,\cdot)\}$ \Comment{mode-specific normalized relevance}
    \State $\mathcal{H}_{\hat{S}} \gets \mathcal{H}_{\hat{S}} \cup \{H(s_i,\cdot)\}$ \Comment{mode-specific nominal reference}
\EndFor
\State \textbf{return} $\mathcal{I}_{\hat{S}},\mathcal{H}_{\hat{S}}$
\end{algorithmic}
\end{algorithm}

Computing explanations for every observation window is expensive, while windows near mode transitions may contain mixed operating behavior.
DiscExplain therefore selects representative nominal windows for each symbolic mode before computing their signal attributions.
To identify suitable windows, the majority-voted mode labels within each window $x_j$ are summarized as
\begin{equation}\label{eq:window_majority_mode}
\bar{s}(x_j)
=
\operatorname{mode}\{\hat{s}_t \mid t\in x_j\}.
\end{equation}
The candidate set for mode $s_i$ is then restricted to windows for which the window-level discretization assignment and the majority-voted window summary agree:
\begin{equation}\label{eq:stableData}
\mathcal{X}_{s_i}
=
\left\{
x_j\in\mathcal{X}
\;\middle|\;
S(x_j)=s_i
\wedge
\bar{s}(x_j)=s_i
\right\}.
\end{equation}
The window purity is defined as the fraction of time steps in $x_j$ whose majority-voted mode agrees with the mode $S(x_j)$ assigned to the window:
\begin{equation}\label{eq:purity}
  \operatorname{purity}(x_j)
  =
  \frac{1}{|T_w|}
  \sum_{t \in x_j}
  \mathbf{1}\bigl(S(x_j)=\hat{s}_t\bigr),
  \qquad x_j \in \mathcal{X}_{s_i}
\end{equation}
where $\mathbf{1}(\cdot)$ is the indicator function.
A high purity indicates that most time steps within a window are assigned to its original window-level mode, while lower values may occur near mode transitions.
We therefore select the $n$ highest-purity windows per mode if available (Alg.~3, line 6):
\begin{equation}\label{eq:getopnPurities}
  \mathcal{X}_{s_i}^{(n)}
  \in
  \operatorname*{arg\,max}_{\substack{A \subseteq \mathcal{X}_{s_i} \\ |A| = m_i}}
  \sum_{x \in A} \operatorname{purity}(x),
  \qquad m_i = \min\{n, |\mathcal{X}_{s_i}|\}.
\end{equation}
Since $\operatorname{purity}$ is evaluated independently per window, the maximizing subset $\mathcal{X}_{s_i}^{(n)}$ is a set of the $m_i$ windows with the highest purity for mode $s_i$.

For the selected windows, we aim to identify which input signals contribute to their assignment to the corresponding symbolic mode.
Since the discretization model outputs a discrete node assignment rather than a continuous quantity, we introduce a real-valued confidence score as the attribution target.
This score is based on the squared distances between the encoder output and the SOM codebook vectors.
Let $d_k(x)$ denote the squared distance between the latent encoding $z_e(x)$ and the embedding $\mathbf{e}_k$ of the $k$-th SOM node:
\begin{equation}\label{eq:node_distance}
  d_k(x) = \left\| z_e(x) - \mathbf{e}_k \right\|^2 .
\end{equation}
These distances define a continuous assignment margin for a target mode $s_i$ with corresponding SOM node index $k_i$:
\begin{equation}\label{eq:confidence_score}
f_{s_i}(x)
=
\min_{j \neq k_i} d_j(x)-d_{k_i}(x).
\end{equation}
A positive margin indicates that the target node is closer to $z_e(x)$ than any competing SOM node.
For categorical discretization models such as CatVAE, the assignment margin is defined analogously as the difference between the target-state logit and the largest competing logit.

The assignment margin serves as the target for TimeSHAP~\cite{bento2021timeshap}, an extension of KernelSHAP~\cite{lundberg2017unified} for sequential data, to identify the input signals relevant to the mode assignment.
For each representative window, the target mode $s_i$ remains fixed during the TimeSHAP perturbations, so that all explanations for this mode refer to the same model output.
The local signal attributions are represented by an additive model of the form
\begin{equation*}
g_{s_i}(z)
=
w_0^{(s_i)}
+
\sum_{v\in\mathcal{V}}
w_v^{(s_i)} z_v,
\end{equation*}
where $z \in \{0,1\}^{|\mathcal{V}|}$ is a coalition vector and $w_v^{(s_i)}$ denotes the attribution of signal $v$ with respect to the fixed confidence target $f_{s_i}$ for the explained window $x$.
The attributions are computed relative to a common reference event $\bar{\mathbf{x}}_{\mathrm{ref}}$, obtained by averaging the events in the preprocessed nominal data.
For Integrated Gradients and Occlusion, the reference event is repeated over the input window to obtain a baseline sequence of the same length as the explained observation.
In TimeSHAP, this reference defines the baseline value $w_0^{(s_i)}$ in the additive model associated with the target mode $s_i$.
The signal attributions sum to the difference between the confidence score and this baseline value, according to the Shapley efficiency property:
\begin{equation}\label{eq:timeshap_wc}
\sum_{v\in\mathcal{V}}
w_v^{(s_i)}(x)
=
f_{s_i}(x)-w_0^{(s_i)}.
\end{equation}
TimeSHAP thus provides signal attributions aggregated across time steps, reflecting signal relevance to the discretization decision rather than physical causal relationships.

To obtain mode-specific signal relevance scores, we average the absolute attributions over representative windows:
\begin{equation}\label{eq:mean_abs_attribution}
I(s_i,v) = \frac{1}{|\mathcal{X}_{s_i}^{(n)}|} \sum_{x\in\mathcal{X}_{s_i}^{(n)}} \left|w_v^{(s_i)}(x)\right|, \qquad v\in\mathcal{V}.
\end{equation}
The resulting scores are normalized across signals within each mode, assuming a positive sum of relevance scores:
\begin{equation}\label{eq:normalized_relevance}
\widetilde{I}(s_i,v) = \frac{I(s_i,v)} {\sum_{v'\in\mathcal{V}} I(s_i,v')}.
\end{equation}

The relevance scores provide the basis for determining which component health assumptions are included in the logical diagnosis rules.
While these scores indicate which signals contribute to the learned mode assignments, they do not capture current signal deviations from nominal behavior.
State-conditioned deviations therefore complement the relevance scores by adapting component selection to the current observation.
\textit{DiscExplain} first derives nominal reference values for each mode and signal.
For a window $x$ and signal $v$, let
\begin{equation}\label{eq:window_signal_mean}
m_v(x) = \frac{1}{|T_w|} \sum_{t\in T_w} x_{t,v}
\end{equation}
denote the mean signal value within the window.

Since nominal signal values may differ between operating modes, the reference ranges are determined separately for each mode $s_i$ and signal $v$.
The lower and upper bounds are given by the $5$th and $95$th percentiles of $m_v(x)$ over the nominal windows $x\in\mathcal{X}_{s_i}$.
Their center is defined as
\begin{equation}\label{eq:state_reference_center}
c_{s_i,v} = \frac{ q_{0.05}(s_i,v) + q_{0.95}(s_i,v) }{2},
\end{equation}
and the corresponding reference half-width as
\begin{equation}\label{eq:state_reference_width}
h_{s_i,v}
=
\max
\left\{
\frac{
q_{0.95}(s_i,v)-q_{0.05}(s_i,v)
}{2},
\;
\alpha R_v,
\;
\varepsilon
\right\}.
\end{equation}
Here, $R_v$ denotes the range of signal $v$ in the nominal reference data.
The terms $\alpha R_v$ and $\varepsilon$ impose relative and absolute minimum half-widths.
This prevents small variations in signals with narrow nominal ranges from producing excessively large deviation scores.
In our implementation, we use $\alpha=0.05$ and $\varepsilon=0.001$.
The resulting mode-specific reference is denoted by $H(s_i,v)=(c_{s_i,v},h_{s_i,v})$.

During inference, the learned reference values are used to evaluate deviations of the observed signals from their nominal mode-specific ranges.
For a diagnosis window $\mathit{OBS}_{a:b}$, the normalized deviation of signal $v$ from the reference of mode $s_i$ is defined as
\begin{equation}\label{eq:state_conditioned_residual}
\eta(s_i,v,\mathit{OBS}_{a:b}) = \min \left\{ \eta_{\max}, \; \max \left[ 0,
\frac{ \left| m_v(\mathit{OBS}_{a:b})-c_{s_i,v} \right|-h_{s_i,v} }{ h_{s_i,v} } \right] \right\},
\end{equation}
where $\eta_{\max}$ limits the influence of extreme deviations on the weighted relevance score. 
In our implementation, we set $\eta_{\max}=20$.
To account for both model relevance and deviations from nominal behavior, the normalized attribution score is weighted by the state-conditioned deviation:
\begin{equation}\label{eq:residual_aware_relevance}
J(s_i,v,\mathit{OBS}_{a:b}) = \widetilde{I}(s_i,v) \left( 1+\eta(s_i,v,\mathit{OBS}_{a:b}) \right).
\end{equation}

Based on this ranking, for each observable mode $s_i$ occurring in the diagnosis window, the $\ell$ highest-ranked signals are selected and mapped to their corresponding diagnostic components:
\begin{equation}\label{eq:component-set}
C_{s_i}(\mathit{OBS}_{a:b}) = \left\{ \mathrm{comp}(v) \;\middle|\; v\in \operatorname{top}_{\ell} \left( \mathcal{V}, J(s_i,v,\mathit{OBS}_{a:b}) \right) \right\} \subseteq \mathit{COMPS}.
\end{equation}

The selected component set thus depends on both the symbolic mode and the current observations, while the rule length $\ell$ controls the number of signals included in each diagnostic rule.

\begin{example}
Consider again the $\mathit{pumping}$ mode from the running example.
Assume that the normalized XAI relevance scores for the signals associated with $P_1$ and $M_3$ are
\[
\widetilde{I}(\mathit{pumping},P_1)=0.47, \qquad \widetilde{I}(\mathit{pumping},M_3)=0.31.
\]
For a current diagnosis window $\mathit{OBS}_{a:b}$, let the corresponding state-conditioned deviations be
\[
\eta(\mathit{pumping},P_1,\mathit{OBS}_{a:b})=0.8, \qquad \eta(\mathit{pumping},M_3,\mathit{OBS}_{a:b})=0.2.
\]
The resulting weighted relevance scores are
\[
J(\mathit{pumping},P_1,\mathit{OBS}_{a:b}) = 0.47(1+0.8)\approx0.85,
\]
\[
J(\mathit{pumping},M_3,\mathit{OBS}_{a:b}) = 0.31(1+0.2)\approx0.37.
\]
Thus, for rule length $\ell=1$, the component set is
\[
C_{\mathit{pumping}}(\mathit{OBS}_{a:b}) = \{P_1\}.
\]
The state-conditioned deviation therefore reinforces the model relevance of $P_1$ for the current observation.
\end{example}

\subsubsection{ResGen -- Residual Symptom Generation (Task T5)}\label{sec:T5}

While DiscExplain identifies diagnostically relevant components, ResGen (Task~T5 of Alg.~\ref{alg:deepautodiag}) provides a residual-based symptom for detecting inconsistencies with nominal behavior.
To this end, \textit{DeepAutoDiag} employs a sequential variational autoencoder (SeqVAE) trained on nominal observation windows to learn the temporal behavior of the multivariate signals.
At inference time, the SeqVAE reconstructs the observed sequence, and deviations between the observation and its reconstruction provide the global anomaly indicator used for diagnosis.

\begin{algorithm}[H]
\caption{\textit{ResGen} -- Residual Model Learning and Thresholding}
\label{alg:resgen}
\begin{algorithmic}[1]
\renewcommand{\algorithmicrequire}{\textbf{Input:}}
\renewcommand{\algorithmicensure}{\textbf{Output:}}
\Require Nominal windowed observations $\mathcal{X}$
\Ensure Trained residual model $\mathit{model}_{\mathrm{res}}$, residual threshold $\tau$
\State $\mathcal{X}_{\mathrm{train}},\mathcal{X}_{\mathrm{val}} \gets \textit{SplitNominalData}(\mathcal{X})$ \Comment{nominal training and validation split}
\State $\mathit{model}_{\mathrm{res}} \gets \textit{TrainSeqVAE}(\mathcal{X}_{\mathrm{train}})$ \Comment{optimize Eq.~\ref{eq:seqvae_loss}}
\State $R_{\mathrm{val}} \gets \left\{ \delta(x) \mid x\in\mathcal{X}_{\mathrm{val}} \right\}$ \Comment{reconstruction residual, Def.~\ref{def:residual}}
\State $\tau \gets \mu(R_{\mathrm{val}}) + 3\sigma(R_{\mathrm{val}})$ \Comment{threshold, Eq.~\ref{eq:threshold_residual}}
\State \textbf{return} $\mathit{model}_{\mathrm{res}},\tau$
\end{algorithmic}
\end{algorithm}

The SeqVAE processes each input window $x\in\mathbb{R}^{|T_w|\times|\mathcal{V}|}$ by encoding the multivariate sequence into a latent distribution with diagonal covariance:
\begin{equation}\label{eq:seqvae_posterior} 
q_{\phi}(z\mid x)=\mathcal{N}\left(\mu_{\phi}(x),\operatorname{diag}\left(\sigma_{\phi}^{2}(x)\right)\right). 
\end{equation}
Subsequently, the latent representation $z$ is decoded to obtain the reconstruction $\hat{x}$.
To learn this reconstruction, the model is trained as a sequence-level $\beta$-VAE using the following loss function:
\begin{equation}\label{eq:seqvae_loss} 
\mathcal{L}_{\mathrm{SeqVAE}}=\frac{1}{|T_w|\,|\mathcal{V}|}\sum_{t=1}^{|T_w|}\sum_{v\in\mathcal{V}}\left(x_{t,v}-\hat{x}_{t,v}\right)^2+\beta D_{\mathrm{KL}}\left(q_{\phi}(z\mid x)\parallel\mathcal{N}(0,I)\right). 
\end{equation}
The first term encourages accurate reconstruction of the complete multivariate sequence, while the second term regularizes the approximate posterior towards a standard normal prior.

After training, we compute the reconstruction residuals according to Def.~\ref{def:residual}.
To determine the anomaly threshold without using operational test data, we compute the reconstruction residuals on separate nominal validation windows.
Let $\mu_{\delta}=\mu(R_{\mathrm{val}})$ and $\sigma_{\delta}=\sigma(R_{\mathrm{val}})$ denote the mean and standard deviation of these validation residuals.
The threshold is then defined as
\begin{equation}\label{eq:threshold_residual} 
\tau=\mu_{\delta}+3\sigma_{\delta}. 
\end{equation}

During inference, the trained SeqVAE reconstructs a diagnosis window $\mathit{OBS}_{a:b}$ and yields the reconstruction residual $\delta(\mathit{OBS}_{a:b})$.
Applying the learned threshold according to Def.~\ref{def:residual_discretization} yields the corresponding binary residual symptom.

\subsubsection{UnionDiag -- Construction of Diagnosis System Descriptions (Task T6)}\label{sec:T6}

The symbolic modes, transition model, and residual model form the basis for the logical diagnosis rules constructed by \textit{UnionDiag} (Alg.~\ref{alg:UnionDiag}) in Task~T6.
These rules relate observable modes and component health assumptions to residual and transition-validity symptoms.
Since the diagnostically relevant component sets depend on the current diagnosis window, the corresponding health conditions are not fixed during Phase~1.
The resulting mode-specific rule templates are therefore instantiated with the observation-dependent component sets during inference in Task~T7.

\begin{algorithm}[ht]
\caption{\textit{UnionDiag} -- Construction of the Diagnosis Rule Structure}
\label{alg:UnionDiag}
\begin{algorithmic}[1]
\renewcommand{\algorithmicrequire}{\textbf{Input:}}
\renewcommand{\algorithmicensure}{\textbf{Output:}}
\Require Unique observable modes $\hat{S}$, automaton $\mathcal{A}$
\Ensure Diagnosis rule structure $\mathit{SD}$
\State $\mathit{SD}\gets\emptyset$
\ForEach{$s_i\in\hat{S}$}
\State $\mathit{succ}_i\gets\textit{ProjectedSuccessors}(\mathcal{A},s_i)$ \Comment{valid successors according to Def.~\ref{def:transitionvalidity}}
\State $\rho_{\mathrm{valid}}(s_i,\cdot)\gets\left(s'\mapsto\mathbf{1}[s'\in\mathit{succ}_i]\right)$ \Comment{transition-validity check, Def.~\ref{def:transitionvalidity}}
\State $\Phi_i(\cdot)\gets\left(s_i\rightarrow\left(h_i(\cdot)\rightarrow\left(\mathit{nom}(r)\wedge\mathit{nom}\bigl(\rho_{\mathrm{valid}}(s_i,\cdot)\bigr)\right)\right)\right)$ \Comment{rule structure, Def.~\ref{def:systemdescription}}
\State $\mathit{SD}\gets\mathit{SD}\cup\{\Phi_i(\cdot)\}$
\EndFor
\State \textbf{return} $\mathit{SD}$
\end{algorithmic}
\end{algorithm}

For each observable mode $s_i\in\hat{S}$, the rule template incorporates the transition-validity condition derived from the learned automaton $\mathcal{A}$ (Def.~\ref{def:transitionvalidity}).
Its truth value is determined during inference from the observed mode transitions.
The placeholder $h_i(\cdot)$ represents the component-health condition associated with mode $s_i$ and is instantiated only when a concrete diagnosis window is processed.
For a diagnosis window $\mathit{OBS}_{a:b}$, Task~T7 determines the observation-dependent component set $C_{s_i}(\mathit{OBS}_{a:b})$ and defines the corresponding health condition as
\begin{equation}\label{eq:observation_health_condition} h_i(\mathit{OBS}_{a:b})=\bigwedge_{c\in C_{s_i}(\mathit{OBS}_{a:b})}\neg\mathit{AB}(c). \end{equation}

The binary residual symptom $r$ is likewise obtained for the current diagnosis window from the SeqVAE reconstruction residual according to Def.~\ref{def:residual_discretization}.

\subsection{Phase 2: Inference and Root-Cause Diagnosis (Task T7)}\label{sec:T7}

Task~T7 applies the artifacts learned in Phase~1 to operational diagnosis windows $\mathit{OBS}_{a:b}$.
For each window, the discretization model and the majority voting procedure first provide the mode sequence used for transition validation, while the residual model derives the binary residual symptom.
The learned relevance scores are then combined with deviations from the corresponding nominal mode-specific references to determine the diagnostic component sets $C_{s_i}(\mathit{OBS}_{a:b})$ for the observable modes occurring in the window.
The resulting component health conditions are used to instantiate the rule structure from Task~T6, yielding the system description used for consistency-based diagnosis.

\begin{algorithm}[ht]
\caption{\textit{ComputeDeepDiag} -- Observation-Dependent Instantiation of \textit{SD} and Diagnosis}
\label{alg:computedeepsdiag}
\begin{algorithmic}[1]
\renewcommand{\algorithmicrequire}{\textbf{Input:}}
\renewcommand{\algorithmicensure}{\textbf{Output:}}

\Require Diagnosis window $\mathit{OBS}_{a:b}$, residual model $\mathit{model}_{\mathrm{res}}$, mode-specific relevance scores $\mathcal{I}_{\hat{S}}$, nominal state references $\mathcal{H}_{\hat{S}}$, automaton $\mathcal{A}$, residual threshold $\tau$, rule length $\ell$, diagnosis rule structure $\mathit{SD}$, aggregated operational mode sequence $\hat{S}_{\mathrm{Real}}$
\Ensure Diagnosis $\Delta$

\State $\hat{S}_{a:b}\gets\textit{ExtractModeSequence}(\hat{S}_{\mathrm{Real}},a,b)$\Comment{majority-voted modes within the diagnosis window}
\State $S_{a:b}\gets\{s_i\mid\exists\,t\in[a,b]:\hat{s}_t=s_i\}$ \Comment{modes occurring in the diagnosis window}

\State $\delta_{a:b}\gets\textit{ReconstructionResidual}(\mathit{model}_{\mathrm{res}},\mathit{OBS}_{a:b})$ \Comment{Def.~\ref{def:residual}}
\State $r\gets d_r(\delta_{a:b},\tau)$ \Comment{Def.~\ref{def:residual_discretization}}

\State $\mathcal{T}^{\mathrm{inv}}_{a:b}\gets\emptyset$
\ForEach{consecutive mode pair $(s,s')$ in $\hat{S}_{a:b}$}
\If{$\rho_{\mathrm{valid}}(s,s')=0$}
\State $\mathcal{T}^{\mathrm{inv}}_{a:b}\gets\mathcal{T}^{\mathrm{inv}}_{a:b}\cup\{(s,s')\}$ \Comment{Def.~\ref{def:transitionvalidity}}
\EndIf
\EndFor

\ForEach{mode $s_i\in S_{a:b}$}
\ForEach{signal $v\in\mathcal{V}$}
\State $\eta(s_i,v,\mathit{OBS}_{a:b})\gets\textit{StateConditionedDeviation}(\mathcal{H}_{\hat{S}},s_i,v,\mathit{OBS}_{a:b})$ \Comment{Eq.~\ref{eq:state_conditioned_residual}}
\State $J(s_i,v,\mathit{OBS}_{a:b})\gets\widetilde{I}(s_i,v)\left(1+\eta(s_i,v,\mathit{OBS}_{a:b})\right)$ \Comment{Eq.~\ref{eq:residual_aware_relevance}}
\EndFor
\State $C_{s_i}(\mathit{OBS}_{a:b})\gets\textit{SelectTopSignalsAndMapToComponents}(J(s_i,\cdot,\mathit{OBS}_{a:b}),\ell)$ \Comment{Eq.~\ref{eq:component-set}}
\State $h_i(\mathit{OBS}_{a:b})\gets\bigwedge_{c\in C_{s_i}(\mathit{OBS}_{a:b})}\neg\mathit{AB}(c)$ \Comment{Eq.~\ref{eq:observation_health_condition}}
\EndFor

\State $\mathit{SD}_{a:b}\gets\textit{Instantiate}(\mathit{SD},S_{a:b},\{h_i(\mathit{OBS}_{a:b})\}_{s_i\in S_{a:b}})$ \Comment{Def.~\ref{def:systemdescription}}
\State $\mathit{SYMOBS}_{a:b}\gets\textit{BuildSymbolicObservations}(\hat{S}_{a:b},r,\mathcal{T}^{\mathrm{inv}}_{a:b})$ \Comment{Def.~\ref{def:diagsys}}
\If{$\mathit{SD}_{a:b}\cup\mathit{SYMOBS}_{a:b}\cup\{{\neg\mathit{AB}(c)\mid c\in\mathit{COMPS}}\}$ is inconsistent}
\State $\Delta\gets\textit{Diagnose}(\mathit{SD}_{a:b},\mathit{COMPS},\mathit{SYMOBS}_{a:b})$ \Comment{Def.~\ref{def:diagnosis}}
\Else
\State $\Delta\gets\emptyset$
\EndIf

\State \textbf{return} $\Delta$

\end{algorithmic}
\end{algorithm}

The operational data are discretized using the model learned in Phase~1, and mode assignments from overlapping windows are aggregated by the same majority voting procedure (Task~T2).
While each input window of the discretization model is assigned to exactly one observable mode according to  Def.~\ref{def:observablemodes}, a diagnosis window may contain multiple observable modes obtained from the aggregated symbolic sequence.
For each diagnosis window, whose length can be chosen independently of the input sequence length of the discretization model, the corresponding subsequence $\hat{S}_{a:b}$ and the set of occurring modes $S_{a:b}$ are then extracted (Alg.~\ref{alg:deepautodiag}, Alg.~\ref{alg:computedeepsdiag}).
For the same diagnosis window, the SeqVAE reconstruction is computed and discretized using the threshold $\tau$ learned in Task~T5 (Alg.~\ref{alg:computedeepsdiag}, lines~3--4).
At the same time, consecutive mode pairs in $\hat{S}_{a:b}$ are checked against the transition-validity relation learned in Task~T3, and any invalid transitions are collected for the current diagnosis window (Alg.~\ref{alg:computedeepsdiag}, lines~5--10).

The instantiation of a mode-specific diagnosis rule requires the relevance scores and nominal reference values to be available from Phase 1.
Consequently, diagnosis rules can only be instantiated for observable modes contained in the set of learned modes $\hat{S}$.
Using the modes identified in $S_{a:b}$, the state-conditioned signal deviations are subsequently combined with the mode-specific relevance scores learned in Task~T4 (Alg.~\ref{alg:computedeepsdiag}, lines~11--15).
The highest-ranked signals are mapped to diagnostic components, whose nominal health assumptions form the mode-specific conditions $h_i(\mathit{OBS}_{a:b})$.
Based on these health conditions, the rule structure learned in Task~T6 is instantiated for the current diagnosis window, yielding the window-specific system description $\mathit{SD}_{a:b}$.
The majority-voted mode sequence, residual symptom, and transition evidence, including the source modes of invalid transitions, form the symbolic observations $\mathit{SYMOBS}_{a:b}$.
The diagnosis procedure then checks whether the symbolic observations are consistent with the instantiated rules under nominal component assumptions.
If an inconsistency is detected, subset-minimal diagnoses are computed according to Def.~\ref{def:diagnosis}.
Otherwise, no diagnosis is returned for the window (Alg.~\ref{alg:computedeepsdiag}, lines~21--26).

%% file: chapter/6_evaluation.tex
\section{Evaluation} \label{Sec: Evaluation}
We first introduce the evaluation systems and experimental setting.
The subtasks of discretization and anomaly detection are then evaluated independently to assess their respective performance within the overall methodology.
Finally, we evaluate the diagnostic performance of the learned system descriptions.

\subsection{Description of CPS Evaluation Systems}
The evaluation systems were selected according to the requirements of the individual subtasks and the overall root-cause diagnosis.
HAI~\cite{moddemann2025hai} provides ground-truth mode annotations and is therefore used to evaluate the discretization task (Sec.~\ref{sec:T1T3}).
Anomaly detection (Sec.~\ref{sec:T5}) is evaluated on HAI and SWaT~\cite{goh2017dataset}, while root-cause diagnosis (Sec.~\ref{sec:T7}) is assessed on HAI, SWaT, and the real-world use case from the International Space Station.

\textbf{HAI Benchmark \cite{moddemann2025hai}:}
The HAI benchmark is based on a modular simulation framework specifically designed to support the evaluation of methods that combine continuous time-series analysis with symbolic reasoning. 
The framework consists of interconnectable process-engineering modules, including mixing, filtering, distillation, and bottling. 
Within each module, continuous process dynamics are coupled with an automaton that defines the operational states and their transitions. 
In contrast to many existing benchmarks, HAI provides ground-truth mode annotations that enable a direct evaluation of the symbolic representations learned by \textit{DiscAutoLearn} (Alg.~\ref{alg:DiscAutoLearn}).

The benchmark comprises ten datasets with different system configurations and levels of complexity, as reflected in their numbers of signals, operational modes, and fault scenarios (Table~\ref{tab:haidataset_overview}).
Each simulation is sampled at 1~Hz and contains an initial nominal operating phase before predefined faults are introduced.
As a result, the generated data capture variations in continuous measurements as well as transitions within the discrete state space.
\begin{table}[ht]
\centering
\caption{Overview of the HAI benchmark, including the number of observed signals, ground-truth operational modes, process modules, and evaluated fault scenarios for each dataset.}
\resizebox{0.45\textwidth}{!}{
\begin{tabular}{lcccc}
\toprule
Dataset & \#Signals & \#Modes & \#Modules & \#Fault Scenarios \\
\midrule
DS1 & 9 & 7 & 1 & 6 \\
DS2 & 9 & 5 & 1 & 6 \\
DS3 & 6 & 3 & 1 & 5 \\
DS4 & 6 & 3 & 1 & 4 \\
DS5 & 15 & 16 & 2 & 10 \\
DS6 & 21 & 13 & 3 & 14 \\
DS7 & 12 & 5 & 2 & 9 \\
DS8 & 21 & 34 & 3 & 15 \\
DS9 & 27 & 21 & 4 & 18 \\
DS10 & 33 & 38 & 4 & 7 \\
\bottomrule
\end{tabular}
}
\label{tab:haidataset_overview}
\end{table}

\begin{figure}[ht]
\centering
\includegraphics[width=0.7\textwidth]{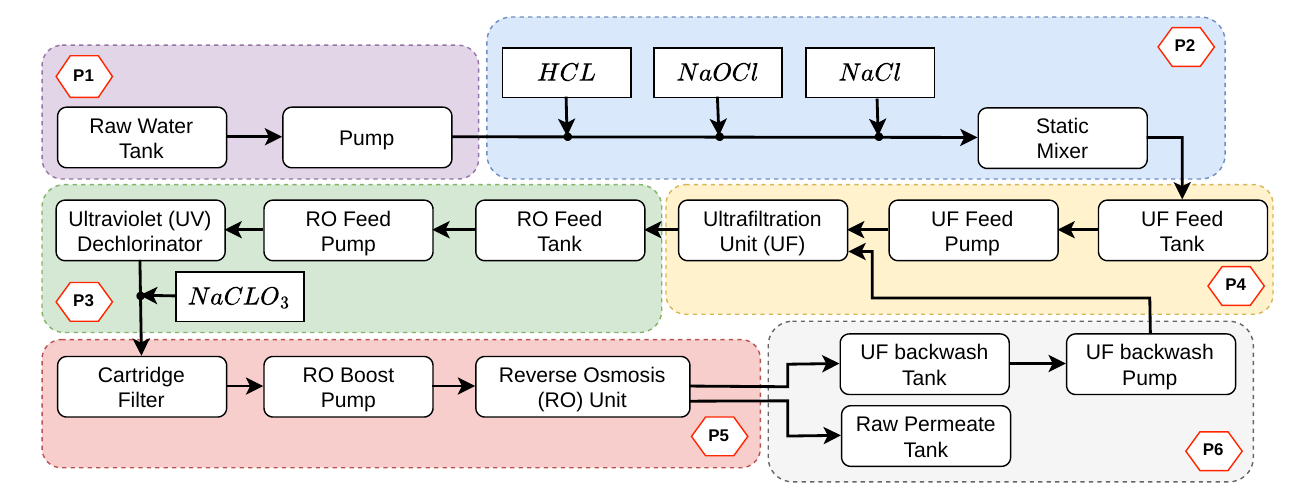}
\caption{SWaT testbed architecture derived from \cite{goh2017dataset}.
}
\label{fig:swat_architecture}
\end{figure}

\textbf{Secure Water Treatment (SWaT) Benchmark \cite{goh2017dataset}:}
The SWaT testbed is a scaled-down water treatment facility designed to reflect industrial water treatment processes.
It combines physical process components with programmable logic controllers, sensors and actuators across six treatment stages (Fig.~\ref{fig:swat_architecture}).
The dataset further contains labeled attack scenarios that provide the ground truth for anomaly detection and root-cause diagnosis.

In line with previous work~\cite{perales2020madics}, a subset of the process variables is removed during preprocessing.
Highly correlated or redundant variables are excluded to reduce strong linear dependencies, while signals exhibiting unstable or inconsistent nominal behavior are removed to avoid compromising the reliability of the anomaly detection evaluation.
The remaining signals define the common input and diagnostic component set used in the anomaly detection and root-cause diagnosis experiments.

\begin{figure}[ht]
\centering
\includegraphics[width=0.6\textwidth]{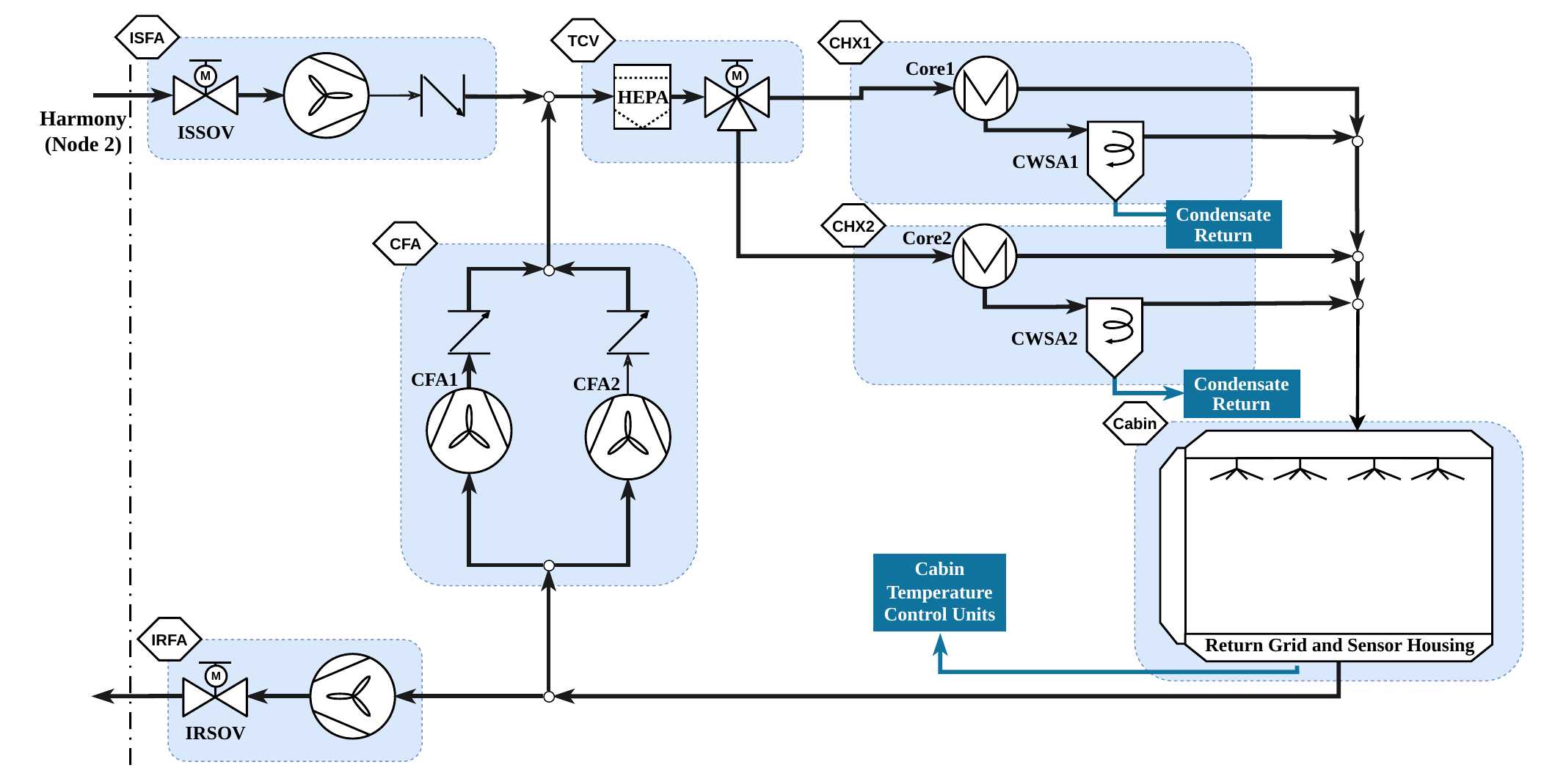}
\caption{Overview of the ECLSS in the Columbus laboratory, highlighting the main component groups (adapted from \cite{doye2012advanced}).
}
\label{fig:eclss_architecture}
\end{figure}

\textbf{Environmental Control and Life Support System (ECLSS) of the ISS \cite{doye2012advanced}:}
The ECLSS of the Columbus laboratory maintains the environmental conditions required for crew operations, including air circulation, temperature control and humidity regulation. 
Its main components include the Inter-module Ventilation Supply Fan Assembly (ISFA), the Inter-module Ventilation Return Fan Assembly (IRFA), two Cabin Fan Assemblies (CFA~1 and CFA~2), a Temperature Control Valve (TCV), and two Condensate Heat Exchangers (CHX~1 and CHX~2) (Fig.~\ref{fig:eclss_architecture}).

The evaluation dataset comprises 183 monitored signals sampled at 1~Hz and grouped according to the corresponding assemblies.
Following the signal-level diagnostic abstraction introduced in Def.~\ref{def:components}, each monitored signal is treated as a diagnostic component, while the assemblies provide higher-level functional groupings.
The dataset contains operational anomalies with root causes identified by system experts, enabling an evaluation of \textit{DeepAutoDiag} on real-world telemetry data.

\subsection{Empirical Evaluation of \textit{DeepAutoDiag}}
The evaluation follows the main stages of \textit{DeepAutoDiag}, covering symbolic representation learning, anomaly detection, and root-cause diagnosis.
To account for variability across training runs, all experiments are repeated with independent random seeds, and the results are reported as means and standard deviations.
However, to keep the evaluation of the individual tasks separate, diagnostic performance is evaluated within known fault intervals.
Within these intervals, the presence of an anomaly symptom is assumed, regardless of whether it originates from residual-based detection or transition monitoring.
This avoids counting missed anomaly detections as diagnostic failures.

All experiments were implemented in Python~3.11 and executed on a Kubernetes cluster, using Kubeflow and Katib for hyperparameter optimization.
GPU-based workloads used NVIDIA A30 and H100 NVL GPUs partitioned via Multi-Instance GPU (MIG), with 6 and 12~GB of GPU memory allocated per partition.
Depending on the experimental campaign, resource limits ranged from 4 to 16 CPU cores and 12 to 48~GiB of RAM per pod.\footnote{The source code will be made publicly available on GitHub upon acceptance.}

\subsubsection{Evaluation of the Discretization Approach} \label{sec:Eval_Disc}
To address RQ1, we investigate how well discretization with a structured latent space captures sequential system behavior and how the resulting symbolic modes correspond to the ground-truth operational modes of the HAI benchmark.
We compare the GRU-layered SOM-VAE used in \textit{DeepAutoDiag} with a SOM-VAE using fully connected linear layers and the CatVAE discretization approach of~\cite{moddemann2024extracting}.
While the CatVAE learns categorical state representations without explicitly preserving neighborhood relationships, the SOM-VAE variants organize their discrete states on a topologically structured map.

Since the learned symbolic modes form the basis for subsequent diagnosis model construction, it is important to assess how well they reflect the underlying operational behavior.
We therefore compare the learned mode assignments with the ground-truth operational modes using Purity~\cite{schutze2008introduction} and the Adjusted Rand Index (ARI)~\cite{hubert1985comparing}.
Purity measures the extent to which each learned mode is dominated by a single ground-truth mode and is defined as

\begin{equation}\label{eq:disc_purity}
\pi(\hat{S}, C) = \frac{1}{N} \sum_{s_i \in \hat{S}}
\max_{c_j \in C} \bigl| s_i \cap c_j \bigr|.
\end{equation}
Here, $s_i$ denotes the set of observations assigned to a learned mode, $c_j$ denotes the set assigned to a ground-truth mode, and $N$ is the total number of evaluated observations.
Since Purity can favor representations with a larger number of clusters, we additionally report ARI, which measures the agreement between the learned and ground-truth partitions while correcting for coincidental agreement.

Beyond the architectural comparison, we examine how the sequence length affects the learned symbolic representations.
The sequence length determines the amount of temporal context available to the model, with shorter windows primarily representing local operating behavior and longer windows being more likely to span transitions between operational modes.
We therefore evaluate sequence lengths of $5$, $10$, $20$, and $50$ systematically rather than reporting only the configuration with the highest test-set performance.
For each model configuration, training is repeated with three independent random seeds.
Model selection and hyperparameter tuning are based on the validation data, while the test data are used only for the final evaluation.
The resulting Purity and ARI scores are then averaged across the three runs, with standard deviations indicating the variability in performance.

For a fair comparison, all three architectures are evaluated using the same sequence lengths and comparable discrete-state capacities.
In case of the CatVAE, the state capacity is defined by the number of categorical latent states, while for the SOM-VAE variants it is defined by the number of nodes in the two-dimensional SOM grid.
We consider a range from $4$ to $144$ to cover both compact and more fine-grained symbolic representations.
The remaining model-specific hyperparameters are selected through Bayesian optimization on the validation data.
This search includes the relevant loss weights, architectural dimensions, and learning rate, together with the temperature parameter $\tau_{\mathrm{temp}}$ for the CatVAE and the SOM-specific coefficients $\alpha$, $\beta$, $\gamma$, and $\lambda_z$ for the SOM-VAE variants.

Table~\ref{tab:hai_discretization_capacity} summarizes the discretization results for each state capacity, aggregated across all HAI datasets and evaluated sequence lengths.
This allows us to compare how the three architectures represent the ground-truth operational modes at different levels of discretization granularity.

\begin{table}[h]
\centering
\caption{Discretization performance on the HAI benchmark across different discrete-state capacities.
Values are aggregated across the HAI datasets and evaluated sequence lengths, with mean $\pm$ standard deviation calculated across three independent seeds.
The best result for each capacity and metric is shown in bold.}
\label{tab:hai_discretization_capacity}
\resizebox{0.75\textwidth}{!}{
\begin{tabular}{c cc cc cc}
\toprule
& \multicolumn{2}{c}{\textbf{CatVAE}}
& \multicolumn{2}{c}{\textbf{SOM-VAE}}
& \multicolumn{2}{c}{\textbf{GRU-layered SOM-VAE}} \\
\cmidrule(lr){2-3}
\cmidrule(lr){4-5}
\cmidrule(lr){6-7}
\textbf{Capacity}
& Purity & ARI
& Purity & ARI
& Purity & ARI \\
\midrule
4
& $\mathbf{0.711 \pm 0.002}$ & $0.450 \pm 0.020$
& $0.711 \pm 0.009$ & $\mathbf{0.476 \pm 0.034}$
& $0.667 \pm 0.015$ & $0.374 \pm 0.030$ \\

9
& $\mathbf{0.801 \pm 0.006}$ & $0.384 \pm 0.017$
& $0.792 \pm 0.003$ & $\mathbf{0.425 \pm 0.011}$
& $0.749 \pm 0.013$ & $0.391 \pm 0.010$ \\

16
& $\mathbf{0.848 \pm 0.008}$ & $0.313 \pm 0.005$
& $0.829 \pm 0.004$ & $0.368 \pm 0.009$
& $0.799 \pm 0.005$ & $\mathbf{0.372 \pm 0.020}$ \\

25
& $\mathbf{0.875 \pm 0.006}$ & $0.259 \pm 0.008$
& $0.854 \pm 0.002$ & $0.319 \pm 0.003$
& $0.842 \pm 0.005$ & $\mathbf{0.329 \pm 0.020}$ \\

36
& $\mathbf{0.894 \pm 0.003}$ & $0.227 \pm 0.005$
& $0.878 \pm 0.003$ & $0.288 \pm 0.009$
& $0.854 \pm 0.003$ & $\mathbf{0.294 \pm 0.033}$ \\

64
& $\mathbf{0.918 \pm 0.001}$ & $0.175 \pm 0.004$
& $0.903 \pm 0.003$ & $0.231 \pm 0.002$
& $0.872 \pm 0.002$ & $\mathbf{0.254 \pm 0.005}$ \\

100
& $\mathbf{0.929 \pm 0.001}$ & $0.146 \pm 0.000$
& $0.915 \pm 0.004$ & $0.200 \pm 0.009$
& $0.880 \pm 0.002$ & $\mathbf{0.215 \pm 0.024}$ \\

144
& $\mathbf{0.935 \pm 0.001}$ & $0.133 \pm 0.005$
& $0.927 \pm 0.001$ & $0.166 \pm 0.004$
& $0.875 \pm 0.002$ & $\mathbf{0.219 \pm 0.002}$ \\
\bottomrule
\end{tabular}
}
\end{table}

Across all three architectures, increasing the state capacity generally leads to higher Purity but lower ARI values.
This effect is strongest for the CatVAE, whose Purity increases from 0.711 to 0.935, while its ARI decreases from 0.450 to 0.133. 
The SOM-VAE variants show the same trend, but maintain higher ARI values than the CatVAE over large parts of the evaluated capacity range.
Differences also emerge between the two SOM-VAE variants.
While the fully connected SOM-VAE achieves the highest ARI at capacities of 4 and 9, the GRU-layered variant performs best from a capacity of 16 onward, despite its consistently lower Purity.

\begin{figure}[ht]
    \centering
    \includegraphics[width=0.7\textwidth]
    {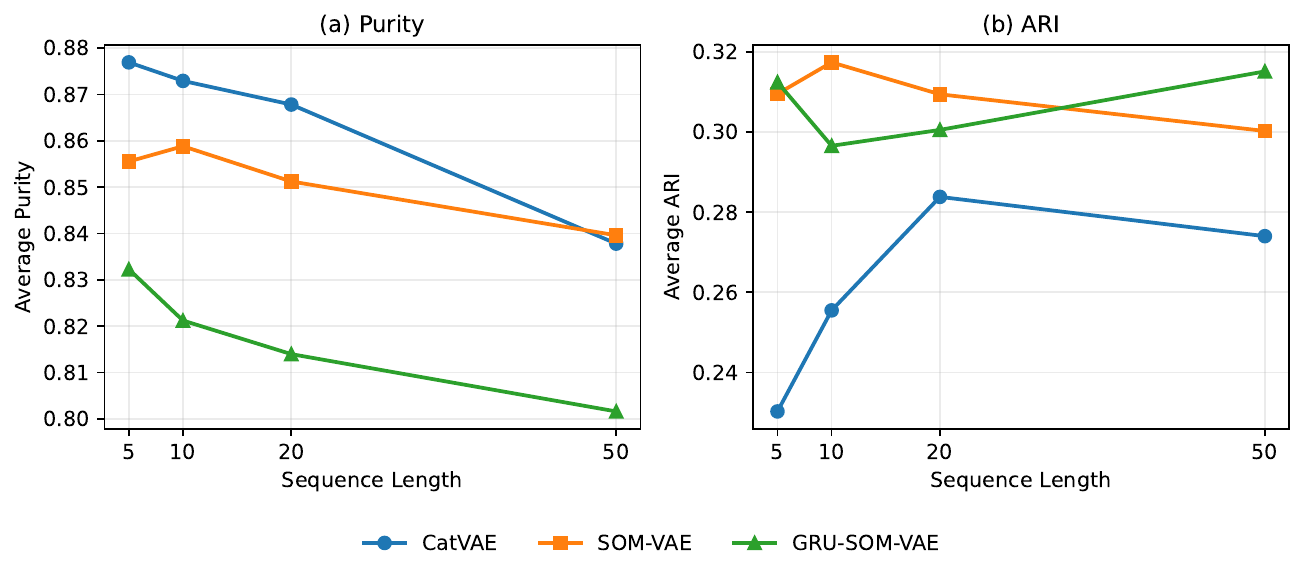}
    \caption{Influence of sequence length on
    (a) Purity and (b) ARI for CatVAE, SOM-VAE, and
    GRU-layered SOM-VAE. Results are aggregated equally over
    the ten HAI datasets and eight evaluated state capacities.}
    \label{fig:sequence_length_sensitivity}
\end{figure}

In addition to the state capacity, the sequence length may also influence discretization performance,  as it determines the amount of temporal context available to the models.
Fig.~\ref{fig:sequence_length_sensitivity} therefore shows Purity and ARI for sequence lengths of 5, 10, 20, and 50, aggregated over all HAI datasets and evaluated state capacities.

For the CatVAE, increasing the sequence length reduces Purity from 0.877 to 0.838.
At the same time, ARI increases from 0.230 at a sequence length of 5 to 0.284 at 20 before decreasing slightly to 0.274 at 50.
This shows that a decrease in Purity does not necessarily indicate poorer agreement with the ground-truth mode structure.
Compared with the CatVAE, the fully connected SOM-VAE exhibits smaller variations in ARI across the evaluated sequence lengths, with values ranging from 0.300 to 0.317.
The GRU-layered SOM-VAE, in turn, achieves its highest ARI of 0.315 at a sequence length of 50.
This suggests that the recurrent variant may benefit from longer temporal contexts in terms of ARI, even though its Purity decreases.

With respect to RQ1, the results indicate that structured symbolic representations can be learned from sequential observations, with both state capacity and sequence length affecting the agreement between learned and ground-truth modes.
The SOM-VAE variants organize the learned states on a topologically structured map, while the GRU-layered variant additionally accounts for temporal dependencies during representation learning.
However, no single architecture is superior across all discretization metrics.
Since the learned symbolic modes form the basis for the subsequent diagnosis model, their suitability must also be evaluated in terms of downstream diagnostic performance.

\subsubsection{Evaluation of Residual- and Transition-Based Symptoms} \label{sec:Anom_Eval}

Following the evaluation of the learned symbolic representations, we examine whether transition violations derived from these representations can complement residual-based anomaly indicators.
The comparison includes three anomaly detection models, namely a Gaussian HMM~\cite{rabiner1989tutorial}, a sequential VAE (SeqVAE)~\cite{higgins2017beta}, and a TCN-VAE~\cite{steude2025data}, whose subsystem-level residual symptoms are combined using a logical OR operation.
Their residual-based symptoms are evaluated both individually and in combination with transition-based symptoms using Event Recall and the composite $F_{c1}$ score~\cite{garg2021evaluation}.
The symptom comparison includes all evaluated transition models to avoid bias towards favorable configurations.
For HAI, the evaluation covers all combinations of the three discretization approaches, investigated sequence lengths, and state capacities across ten datasets comprising 94 anomaly scenarios and three common random seeds, resulting in 2,880 learned automata.
The SWaT evaluation considers the three discretization models across four sequence lengths and five random seeds, resulting in 60 learned automata.
We include ten attack scenarios, excluding Attack 25 because one of its documented targets is not included in the diagnostic component set.
Thus, a complete diagnosis of this attack is not possible for our approach.
Finally, the results are aggregated equally across the evaluated configurations for each transition source and benchmark.

\begin{table}[ht]
\centering
\caption{Evaluation of residual- and transition-based symptoms on HAI and SWaT.
Event Recall (ER) in percent and the composite $F_{c1}$ score are reported as mean and standard deviation across the corresponding training seeds.}
\label{tab:symptom_ablation}

\small
\setlength{\tabcolsep}{3.5pt}
\renewcommand{\arraystretch}{1.12}

\resizebox{0.95\textwidth}{!}{
\begin{tabular}{@{}ll cc cc cc@{}}
\toprule
\textbf{Dataset}
& \textbf{Symptom configuration}
& \multicolumn{2}{c}{\textbf{HMM}}
& \multicolumn{2}{c}{\textbf{SeqVAE}}
& \multicolumn{2}{c}{\textbf{TCN-VAE}} \\
\cmidrule(lr){3-4}
\cmidrule(lr){5-6}
\cmidrule(lr){7-8}

&
&
\text{ER}
& \textbf{$F_{c1}$}
& \text{ER}
& \textbf{$F_{c1}$}
& \text{ER}
& \textbf{$F_{c1}$} \\
\midrule

\multirow{4}{*}{HAI}
& Residual only
& $77.83 \pm 1.04$
& $0.8517 \pm 0.0092$
& $97.47 \pm 0.13$
& $0.9745 \pm 0.0006$
& $85.69 \pm 1.81$
& $0.8855 \pm 0.0186$ \\

& + CatVAE transition
& $86.09 \pm 0.64$
& $0.9066 \pm 0.0055$
& $97.68 \pm 0.06$
& $0.9755 \pm 0.0001$
& $89.93 \pm 1.08$
& $0.9139 \pm 0.0117$ \\

& + SOM-VAE transition
& $\mathbf{90.30 \pm 0.39}$
& $\mathbf{0.9340 \pm 0.0029}$
& $\mathbf{97.77 \pm 0.14}$
& $\mathbf{0.9759 \pm 0.0006}$
& $\mathbf{91.75 \pm 0.89}$
& $\mathbf{0.9257 \pm 0.0090}$ \\

& + GRU-SOM-VAE transition
& $88.47 \pm 0.38$
& $0.9227 \pm 0.0026$
& $97.69 \pm 0.03$
& $0.9755 \pm 0.0001$
& $90.97 \pm 0.78$
& $0.9203 \pm 0.0092$ \\

\midrule

\multirow{4}{*}{SWaT}
& Residual only
& $79.50 \pm 4.11$
& $0.6837 \pm 0.0270$
& $99.50 \pm 1.12$
& $0.8492 \pm 0.0095$
& $87.50 \pm 3.54$
& $0.6503 \pm 0.0208$ \\

& + CatVAE transition
& $83.50 \pm 2.85$
& $0.7131 \pm 0.0334$
& $99.50 \pm 1.12$
& $0.8492 \pm 0.0095$
& $88.00 \pm 3.26$
& $0.6518 \pm 0.0201$ \\

& + SOM-VAE transition
& $\mathbf{94.00 \pm 2.24}$
& $\mathbf{0.7847 \pm 0.0270}$
& $\mathbf{100.00 \pm 0.00}$
& $\mathbf{0.8515 \pm 0.0088}$
& $\mathbf{92.00 \pm 2.74}$
& $\mathbf{0.6672 \pm 0.0091}$ \\

& + GRU-SOM-VAE transition
& $89.50 \pm 5.42$
& $0.7376 \pm 0.0285$
& $99.50 \pm 1.12$
& $0.8490 \pm 0.0095$
& $91.00 \pm 2.24$
& $0.6627 \pm 0.0160$ \\

\bottomrule
\end{tabular}
}
\end{table}
The results of this comparison are summarized in Table~\ref{tab:symptom_ablation} and show that combining residual- and transition-based symptoms improves the performance of the HMM and TCN-VAE on HAI across all three transition sources.
The largest improvements are obtained using transitions derived from the SOM-VAE.
For the HMM, Event Recall increases from 77.83\% to 90.30\% and $F_{c1}$ from 0.852 to 0.934.
The TCN-VAE shows a similar improvement, with an Event Recall increasing from 85.69\% to 91.75\% and $F_{c1}$ from 0.885 to 0.926.
The SeqVAE already achieves high Event Recall using residual-based symptoms alone and therefore shows only minor improvements when transition information is added.
A similar pattern can be observed on SWaT, where both the HMM and TCN-VAE benefit from transition information.
With SOM-VAE transitions, Event Recall increases from 79.50\% to 94.00\% for the HMM and from 87.50\% to 92.00\% for the TCN-VAE.
In contrast, the Event Recall for the SeqVAE remains nearly unchanged, with a value of 99.50\% already achieved using residual-based symptoms alone.
The similar results on HAI and SWaT suggest that the contribution of transition information depends on the performance of the underlying anomaly detector.
Unlike the SeqVAE, the HMM and TCN-VAE miss more anomalous events when relying on residual symptoms alone.
Transition violations can therefore complement these indicators by identifying deviations from the learned symbolic process behavior.
However, the extent of these improvements also depends on the discretization model used to construct the automaton.
Across both datasets, the SOM-VAE transitions provide the largest average improvement.
These findings support combining both symptom sources in the subsequent diagnosis workflow, where residual anomalies and transition violations can serve as complementary indicators of inconsistent system behavior.

\subsubsection{Evaluation of DeepAutoDiag for Root-Cause Diagnosis} \label{Sec:Eval_Diag}

Building on the evaluation of the individual symptom sources, we address RQ2 by examining whether the automatically extracted component dependencies support consistency-based root-cause diagnosis. 
Since no independent ground truth of the dependency structure is available, we assess its diagnostic value through the identification of fault causes.
Following the consistency-based diagnosis framework~\cite{de1987diagnosing,reiter1987theory}, we consider an event exactly diagnosed when at least one of the computed diagnosis candidates matches an accepted reference diagnosis.
In addition to this criterion, we use the diagnostic utility measure of \cite{pill2026practical}, which reflects the usefulness of the diagnosis results for subsequent fault isolation.
For this measure, we consider the union of the components contained in the diagnosis candidates of each fault event.
The same utility measure is applied across all three evaluation systems, while the event-level aggregation is specified for the respective experiments.

To investigate how the choice of symbolic representation and explainability method affects diagnostic performance, we compare CatVAE, SOM-VAE, and GRU-layered SOM-VAE in combination with Integrated Gradients, Occlusion, and TimeSHAP.
We also examine whether deviations from nominal mode-specific behavior improve the diagnostic value of the extracted dependencies.
The comparison includes the original XAI-based relevance, residual-weighted relevance, and an additional experimental variant that applies a deviation threshold to determine whether a mode-specific rule is included.
A rule is included if at least one of its normalized state-conditioned deviations reaches or exceeds the fixed threshold of $1$.
According to Eq.~(\ref{eq:state_conditioned_residual}), this corresponds to a deviation from the nominal reference range by at least its half-width.
Otherwise, the entire rule is excluded.
For the included rules, component selection continues to use the residual-weighted relevance ranking, regardless of whether individual components exceed this threshold.
On HAI, the comparison covers all evaluated sequence lengths, state capacities, and datasets, with rule lengths ranging from one to six considered separately.
Within each dataset, sequence lengths, state capacities, and explainability methods contribute equally, and the resulting values are then aggregated across the ten HAI datasets.
Since the final aggregation is performed across datasets, the reported standard deviation reflects differences between the datasets rather than between training seeds.
\begin{figure*}[ht]
    \centering
    \includegraphics[width=0.9\textwidth]{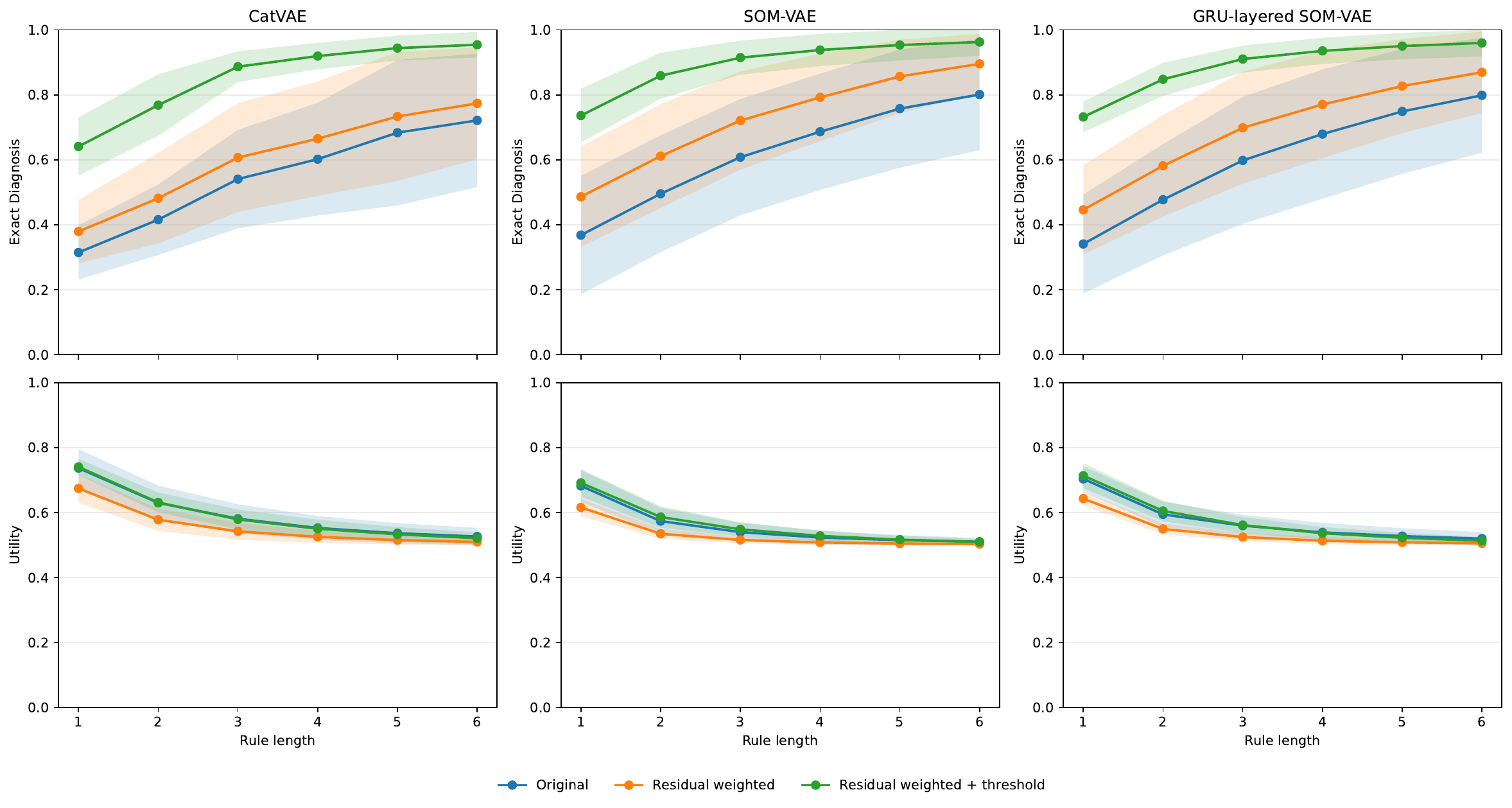}
    \caption{
    Diagnostic performance on HAI across rule lengths for CatVAE, SOM-VAE, and GRU-layered SOM-VAE.
    The top row shows Exact Diagnosis and the bottom row shows Utility.
    Each column corresponds to one symbolic representation and compares the original XAI-based relevance, residual-weighted relevance, and residual-weighted relevance with the additional deviation threshold.
    Lines denote the equally weighted mean across the ten HAI datasets, while the shaded regions indicate the corresponding standard deviation.
    }
    \label{fig:rq2_hai_diagnosis}
\end{figure*}

Figure~\ref{fig:rq2_hai_diagnosis} shows the diagnostic performance for the selected relevance variants and rule lengths.
Across all three representations, Exact Diagnosis increases with rule length, but the magnitude of this increase depends on how the component relevance is determined.
The original XAI-based dependencies provide the lowest values over most of the evaluated range, whereas residual weighting improves the results and the additional deviation threshold produces the largest improvements.
These improvements are particularly large for short rules, where the limited number of selected components makes the diagnosis more sensitive to the relevance ranking and the inclusion of mode-specific rules.
While longer rules improve Exact Diagnosis, their effect on diagnostic Utility differs.
As rule length increases, the diagnosis considers a larger set of components, reducing its ability to narrow down the potential fault causes.
Despite these gains in Exact Diagnosis, the additional deviation threshold has comparatively little effect on Utility.
Since these results are aggregated across the explainability methods, we further examine how the choice of attribution method influences diagnostic performance.
Table~\ref{tab:rq2_hai_xai_gate} presents the results for Integrated Gradients, Occlusion, and TimeSHAP using residual-weighted relevance with the additional deviation threshold.
For this comparison, we consider three representative rule lengths of one, three, and six.

\begin{table*}[ht]
\centering
\caption{
Diagnostic performance on HAI using residual-weighted relevance combined with the additional deviation threshold, evaluated across symbolic representations and explainability methods.
E and U denote Exact Diagnosis and Diagnostic Utility, respectively, and RL denotes the rule length.
Values are reported as mean $\pm$ standard deviation across the ten HAI datasets.
The best values are highlighted in bold.
}
\label{tab:rq2_hai_xai_gate}

\resizebox{0.97\textwidth}{!}{
\begin{tabular}{llcccccc}
\toprule
\textbf{Representation}
& \textbf{Explainability}
& \textbf{E@RL1}
& \textbf{U@RL1}
& \textbf{E@RL3}
& \textbf{U@RL3}
& \textbf{E@RL6}
& \textbf{U@RL6} \\
\midrule

CatVAE
& Integrated Gradients
& $0.637 \pm 0.096$
& $\mathbf{0.750 \pm 0.021}$
& $0.877 \pm 0.054$
& $\mathbf{0.585 \pm 0.032}$
& $0.949 \pm 0.041$
& $\mathbf{0.524 \pm 0.020}$ \\

& Occlusion
& $0.616 \pm 0.087$
& $0.741 \pm 0.028$
& $0.873 \pm 0.058$
& $0.581 \pm 0.032$
& $0.951 \pm 0.042$
& $0.523 \pm 0.019$ \\

& TimeSHAP
& $\mathbf{0.669 \pm 0.101}$
& $0.731 \pm 0.031$
& $\mathbf{0.910 \pm 0.038}$
& $0.571 \pm 0.029$
& $\mathbf{0.963 \pm 0.039}$
& $0.517 \pm 0.015$ \\

\midrule

SOM-VAE
& Integrated Gradients
& $0.725 \pm 0.090$
& $0.687 \pm 0.041$
& $0.911 \pm 0.052$
& $0.546 \pm 0.024$
& $0.962 \pm 0.043$
& $0.509 \pm 0.010$ \\

& Occlusion
& $0.740 \pm 0.089$
& $0.689 \pm 0.044$
& $0.915 \pm 0.055$
& $0.546 \pm 0.021$
& $0.962 \pm 0.043$
& $0.510 \pm 0.010$ \\

& TimeSHAP
& $\mathbf{0.744 \pm 0.079}$
& $\mathbf{0.698 \pm 0.041}$
& $\mathbf{0.917 \pm 0.055}$
& $\mathbf{0.553 \pm 0.021}$
& $\mathbf{0.964 \pm 0.042}$
& $\mathbf{0.510 \pm 0.008}$ \\

\midrule

GRU-layered SOM-VAE
& Integrated Gradients
& $0.739 \pm 0.047$
& $\mathbf{0.715 \pm 0.038}$
& $0.912 \pm 0.042$
& $\mathbf{0.562 \pm 0.024}$
& $\mathbf{0.961 \pm 0.042}$
& $\mathbf{0.513 \pm 0.012}$ \\

& Occlusion
& $\mathbf{0.749 \pm 0.046}$
& $0.710 \pm 0.038$
& $\mathbf{0.914 \pm 0.042}$
& $0.561 \pm 0.025$
& $0.959 \pm 0.041$
& $\mathbf{0.513 \pm 0.012}$ \\

& TimeSHAP
& $0.708 \pm 0.057$
& $\mathbf{0.715 \pm 0.040}$
& $0.905 \pm 0.042$
& $\mathbf{0.562 \pm 0.025}$
& $0.960 \pm 0.041$
& $\mathbf{0.513 \pm 0.011}$ \\

\bottomrule
\end{tabular}
}
\end{table*}

As reported in Table~\ref{tab:rq2_hai_xai_gate}, the relative performance of the explainability methods varies across the symbolic representations.
For CatVAE, TimeSHAP yields the highest Exact Diagnosis at all three rule lengths, whereas Integrated Gradients achieves the highest Utility.  
The performance differences are smaller for SOM-VAE,  with TimeSHAP achieving the highest or nearly highest values for both metrics.
With the GRU-layered SOM-VAE, Occlusion achieves the highest Exact Diagnosis at rule length one, while the methods show more similar results for longer rules.
These differences may be related to the underlying latent representations.
CatVAE uses a categorical latent representation without an explicit topological structure, whereas SOM-VAE organizes the discrete states in a structured latent space.
In addition to the symbolic representation, the rule length influences how strongly differences between the explainability methods affect the diagnosis.
For short rules, only the highest-ranked components are selected, making the resulting diagnosis particularly sensitive to differences in the attribution rankings.
As the rule length increases, larger parts of the rankings are included and the resulting component sets may overlap more strongly.

Overall, the HAI results show that automatically extracted component dependencies can support consistency-based root-cause diagnosis across different symbolic representations and explainability methods.
In particular, incorporating deviations from nominal mode-specific behavior improves Exact Diagnosis, with the additional deviation threshold providing the largest gains for short rules.
Although the choice of explainability method also influences the results, the differences between methods decrease for longer rules.

\begin{figure*}[ht]
\centering
\includegraphics[width=0.95\textwidth]{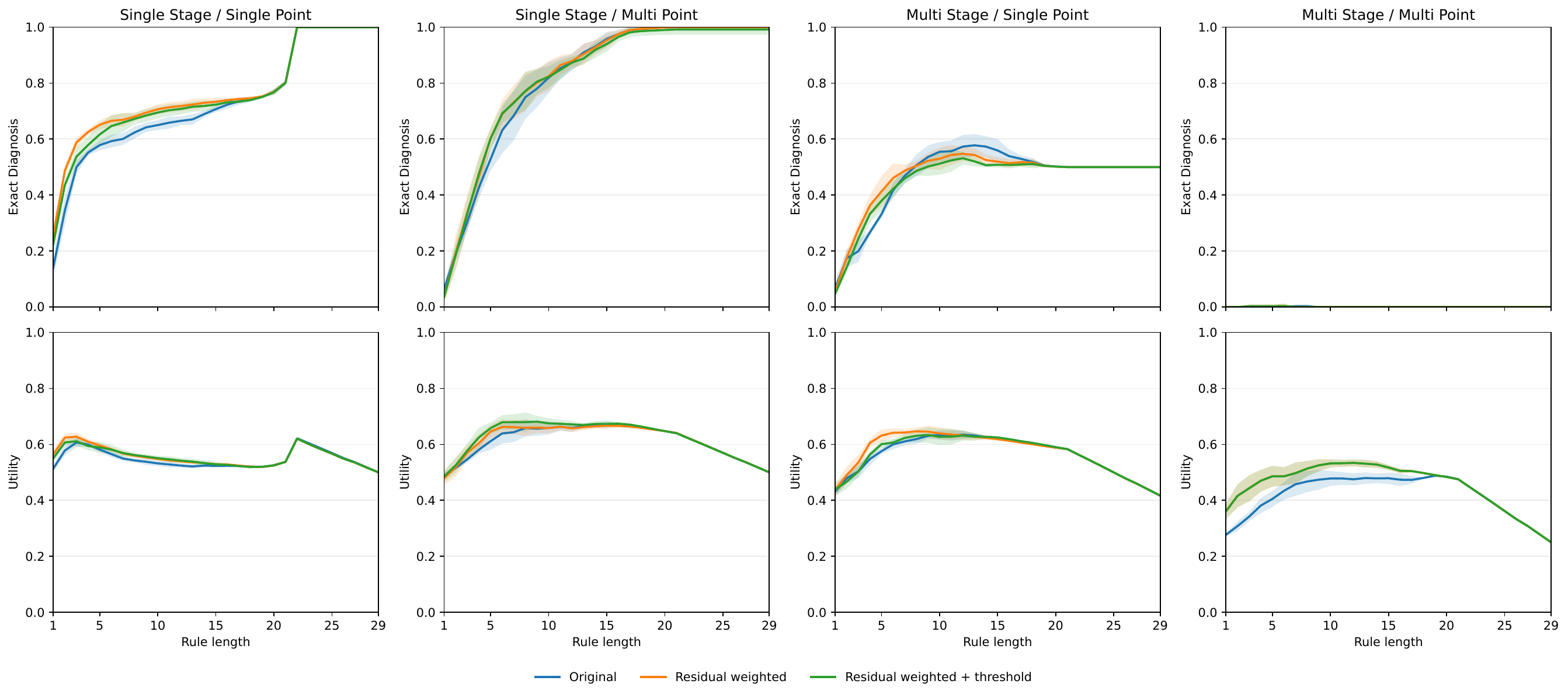}
\caption{
Diagnostic performance on SWaT across rule lengths for the four attack categories.
The top row shows Exact Diagnosis and the bottom row shows Utility.
The original XAI-based dependencies are compared with residual-weighted relevance and residual-weighted relevance with the additional deviation threshold.
Symbolic representations, explainability methods, and sequence lengths contribute equally to the aggregated curves.
Lines denote the mean across five seeds, while the shaded regions indicate the corresponding standard deviation.
}
\label{fig:rq2_swat_diagnosis}
\end{figure*}

To investigate whether the improvements observed on HAI also extend to systems with different process dynamics and fault characteristics, we evaluate \textit{DeepAutoDiag} on the SWaT dataset.
The evaluation considers the ten attacks that are compatible with the diagnostic component set and distinguishes between Single Stage / Single Point, Single Stage / Multi Point, Multi Stage / Single Point, and Multi Stage / Multi Point scenarios.
We consider model input sequences of 10, 20, 50, and 100 seconds, with a fixed diagnosis window of 10 seconds and rule lengths ranging from one to 29.
As with HAI, diagnosis is evaluated within the known attack intervals.
Figure~\ref{fig:rq2_swat_diagnosis} illustrates how Exact Diagnosis and Utility change with rule length across the four attack categories.
The curves compare original XAI-based dependencies with residual-weighted relevance with and without the additional deviation threshold, while symbolic representations, explainability methods, and sequence lengths contribute equally to the aggregation.

The effects of residual weighting and the additional deviation threshold vary across attack categories and rule lengths.
The largest improvements in Exact Diagnosis from residual weighting are observed for Single Stage attacks at short rule lengths.
Since short rules contain only a few selected components, the residual weighting can improve diagnostic performance by assigning greater relevance to signals that deviate from their nominal mode-specific behavior.
As the rule length increases, the differences between the three relevance variants become smaller. 
For Single Stage / Single Point attacks, Exact Diagnosis eventually reaches 1.0, while for Single Stage / Multi Point attacks it approaches this value more gradually.
In both categories, the additional deviation threshold yields similar results to residual weighting.

In contrast to the Single Stage attacks, increasing the rule length does not lead to complete recovery for the Multi Stage attacks.
For Multi Stage / Single Point attacks, Exact Diagnosis initially increases before decreasing to 0.500 for all three variants. 
At intermediate rule lengths, the original XAI-based dependencies yield slightly higher Exact Diagnosis than the residual-weighted variants. 
For Multi Stage / Multi Point attacks, Exact Diagnosis remains close to zero despite positive Utility.
However, since this fault category contains only one evaluated anomaly, the result cannot be generalized to Multi Stage / Multi Point attacks more broadly.
The Utility curves nevertheless show that residual weighting helps narrow down the potential fault causes, particularly at short and intermediate rule lengths.
Improvements in Utility can also be observed for the other attack categories at shorter rule lengths, although the differences between the relevance variants are smaller. 

The aggregation across explainability methods and symbolic representations masks differences between individual model configurations.
Table~\ref{tab:rq2_swat_xai_seq10_rl15} therefore reports the results at a fixed sequence length of ten and a rule length of 15.
All results in this table use residual-weighted relevance with the additional deviation threshold.

\begin{table*}[ht]
\centering
\caption{
Diagnostic performance of residual-weighted dependency extraction with the
additional deviation threshold on SWaT for sequence length 10 and rule length 15,
using the nominal training mean repeated over the input window as the XAI baseline.
Results are reported separately for the four attack categories and explainability methods.
Values are mean $\pm$ standard deviation across five training seeds;
TimeSHAP repetitions are averaged within each training seed.
For each explainability method and attack category, the best positive Exact Diagnosis
and the best Utility across the three symbolic representations are highlighted in bold.
Bold highlighting is based on unrounded means.
}
\label{tab:rq2_swat_xai_seq10_rl15}

\resizebox{\textwidth}{!}{
\begin{tabular}{llcccccc}
\toprule
\textbf{Attack Category}
& \textbf{Explainability}
& \multicolumn{2}{c}{\textbf{CatVAE}}
& \multicolumn{2}{c}{\textbf{SOM-VAE}}
& \multicolumn{2}{c}{\textbf{GRU-layered SOM-VAE}} \\
\cmidrule(lr){3-4}
\cmidrule(lr){5-6}
\cmidrule(lr){7-8}
&
& \textbf{Exact}
& \textbf{Utility}
& \textbf{Exact}
& \textbf{Utility}
& \textbf{Exact}
& \textbf{Utility} \\
\midrule

Single Stage / Single Point
& Integrated Gradients
& $\mathbf{0.750 \pm 0.000}$
& $0.540 \pm 0.009$
& $\mathbf{0.750 \pm 0.000}$
& $\mathbf{0.541 \pm 0.007}$
& $\mathbf{0.750 \pm 0.000}$
& $\mathbf{0.541 \pm 0.002}$ \\

& Occlusion
& $\mathbf{0.750 \pm 0.000}$
& $\mathbf{0.542 \pm 0.007}$
& $\mathbf{0.750 \pm 0.000}$
& $0.541 \pm 0.006$
& $\mathbf{0.750 \pm 0.000}$
& $0.536 \pm 0.004$ \\

& TimeSHAP
& $\mathbf{0.750 \pm 0.000}$
& $\mathbf{0.530 \pm 0.004}$
& $\mathbf{0.750 \pm 0.000}$
& $0.525 \pm 0.002$
& $\mathbf{0.750 \pm 0.000}$
& $0.528 \pm 0.007$ \\

\midrule

Single Stage / Multi Point
& Integrated Gradients
& $\mathbf{1.000 \pm 0.000}$
& $\mathbf{0.709 \pm 0.008}$
& $\mathbf{1.000 \pm 0.000}$
& $0.688 \pm 0.006$
& $\mathbf{1.000 \pm 0.000}$
& $0.689 \pm 0.019$ \\

& Occlusion
& $\mathbf{1.000 \pm 0.000}$
& $\mathbf{0.713 \pm 0.010}$
& $\mathbf{1.000 \pm 0.000}$
& $0.695 \pm 0.007$
& $\mathbf{1.000 \pm 0.000}$
& $0.693 \pm 0.015$ \\

& TimeSHAP
& $0.900 \pm 0.149$
& $0.656 \pm 0.077$
& $\mathbf{1.000 \pm 0.000}$
& $0.665 \pm 0.005$
& $0.867 \pm 0.217$
& $\mathbf{0.665 \pm 0.048}$ \\

\midrule

Multi Stage / Single Point
& Integrated Gradients
& $\mathbf{0.500 \pm 0.000}$
& $\mathbf{0.636 \pm 0.023}$
& $\mathbf{0.500 \pm 0.000}$
& $0.619 \pm 0.007$
& $\mathbf{0.500 \pm 0.000}$
& $0.621 \pm 0.010$ \\

& Occlusion
& $\mathbf{0.500 \pm 0.000}$
& $0.599 \pm 0.100$
& $\mathbf{0.500 \pm 0.000}$
& $\mathbf{0.626 \pm 0.010}$
& $\mathbf{0.500 \pm 0.000}$
& $0.621 \pm 0.014$ \\

& TimeSHAP
& $0.500 \pm 0.000$
& $\mathbf{0.636 \pm 0.026}$
& $\mathbf{0.600 \pm 0.224}$
& $0.603 \pm 0.008$
& $0.500 \pm 0.000$
& $0.613 \pm 0.007$ \\

\midrule

Multi Stage / Multi Point
& Integrated Gradients
& $0.000 \pm 0.000$
& $0.502 \pm 0.068$
& $0.000 \pm 0.000$
& $\mathbf{0.536 \pm 0.006}$
& $0.000 \pm 0.000$
& $0.527 \pm 0.012$ \\

& Occlusion
& $0.000 \pm 0.000$
& $\mathbf{0.544 \pm 0.016}$
& $0.000 \pm 0.000$
& $0.536 \pm 0.006$
& $0.000 \pm 0.000$
& $0.538 \pm 0.018$ \\

& TimeSHAP
& $0.000 \pm 0.000$
& $0.486 \pm 0.031$
& $0.000 \pm 0.000$
& $0.503 \pm 0.010$
& $0.000 \pm 0.000$
& $\mathbf{0.510 \pm 0.010}$ \\

\bottomrule
\end{tabular}
}
\end{table*}

The results show that the relative performance of the explainability methods varies across attack categories and symbolic representations.
In the Single Stage / Single Point category, all explainability methods and symbolic representations achieve the same Exact Diagnosis of 0.750, while the differences in Utility remain small.
The Single Stage / Multi Point results differ, with Integrated Gradients and Occlusion achieving an Exact Diagnosis of 1.000 across all three symbolic representations, whereas TimeSHAP achieves this value only with SOM-VAE.
For Multi Stage / Single Point attacks, the choice of explainability method has less influence on Exact Diagnosis.
Here, most combinations achieve an Exact Diagnosis of 0.500, with TimeSHAP reaching 0.600 for SOM-VAE. 
The highest Utility is obtained with Integrated Gradients and TimeSHAP for CatVAE.
However, for Multi Stage / Multi Point attacks, none of the evaluated combinations achieves an exact diagnosis.
Occlusion nevertheless yields the highest Utility with CatVAE and the GRU-layered SOM-VAE, while Integrated Gradients and Occlusion achieve the same Utility for SOM-VAE.

Overall, no single explainability method performs best across all attack categories and symbolic representations on SWaT.
This contrasts with HAI, where TimeSHAP performs more consistently across the evaluated representations.
The SWaT evaluation also shows that the improvement obtained from residual information is not uniform across fault types.
Residual weighting improves the Exact Diagnosis particularly for Single Stage attacks at shorter rule lengths, whereas the additional deviation threshold does not consistently improve the results.
SWaT therefore extends the HAI evaluation by showing that the usefulness of the extracted dependencies depends not only on the learning configuration but also on the structure of the fault being diagnosed.

Following the evaluation on HAI and SWaT, we apply \textit{DeepAutoDiag} to operational data from the ECLSS of the ISS Columbus laboratory (Fig.~\ref{fig:eclss_architecture}).
As with HAI and SWaT, root-cause diagnosis is evaluated within documented anomaly intervals independently of the anomaly detection result and set the model input sequences to 100 seconds.
We therefore restrict the evaluation to anomalies with a documented duration of at least 100 seconds, covering at least one complete input sequence.
In the following, Table~\ref{tab:eclss_exact_utility_rl15} compares the three relevance variants across the symbolic representations and explainability methods at a fixed rule length of 15.

\begin{table*}[h]
\centering
\caption{
Diagnostic performance on ECLSS 2020/2021 across
symbolic representations, explainability methods,
and relevance variants.
The evaluation considers 14 anomalies with a duration of at least 100 seconds.
Diagnostic Utility is averaged over the anomaly events for which the faulty component is included in at least one diagnosis candidate.
The highest values for each metric are highlighted.
}
\label{tab:eclss_exact_utility_rl15}

\resizebox{0.8\textwidth}{!}{
\begin{tabular}{llcccccc}
\toprule
\textbf{Representation}
& \textbf{Explainability}
& \multicolumn{2}{c}{\textbf{Original}}
& \multicolumn{2}{c}{\textbf{Residual weighted}}
& \multicolumn{2}{c}{\textbf{Residual weighted + threshold}} \\
\cmidrule(lr){3-4}
\cmidrule(lr){5-6}
\cmidrule(lr){7-8}
& & \textbf{Exact} & \textbf{Utility}
& \textbf{Exact} & \textbf{Utility}
& \textbf{Exact} & \textbf{Utility} \\
\midrule

CatVAE
& TimeSHAP
& \textbf{0.214} & 0.887
& 0.143 & 0.860
& 0.143 & 0.864  \\

& Integrated Gradients
& \textbf{0.214} & \textbf{0.902}
& \textbf{0.429} & \textbf{0.914} 
& \textbf{0.429} & \textbf{0.915} \\

& Occlusion
& \textbf{0.214} & 0.887
& 0.286 & 0.864 
& 0.286 & 0.868 \\

\midrule

SOM-VAE
& TimeSHAP
& \textbf{0.571} & 0.819
& 0.714 & 0.806 
& 0.714 & 0.811  \\

& Integrated Gradients
& 0.500 & 0.823 
& 0.643 & \textbf{0.827}
& 0.643 & \textbf{0.831} \\

& Occlusion
& 0.500 & \textbf{0.827}
& \textbf{0.786} & 0.818 
& \textbf{0.786} & 0.823 \\

\midrule

GRU-layered SOM-VAE
& TimeSHAP
& 0.714 & 0.801 
& 0.714 & 0.800 
& 0.714 & 0.809  \\

& Integrated Gradients
& \textbf{0.786} & \textbf{0.806}
& 0.786 & \textbf{0.816}
& \textbf{0.786} & \textbf{0.827} \\

& Occlusion
& 0.500 & 0.794
& \textbf{0.857} & 0.792 
& \textbf{0.786} & 0.799  \\

\bottomrule
\end{tabular}
}
\end{table*}

As reported in Table~\ref{tab:eclss_exact_utility_rl15}, both SOM-VAE variants achieve higher Exact Diagnosis than CatVAE across all evaluated explainability methods and relevance variants.
Using the original relevance, the GRU-layered SOM-VAE achieves the highest Exact Diagnosis of 0.786 with Integrated Gradients.
With residual weighting, Exact Diagnosis improves for six of the nine combinations.
The SOM-VAE benefits from residual weighting across all three explainability methods, while the largest improvement is observed for the GRU-layered SOM-VAE with Occlusion, from 0.500 to 0.857.
Adding the deviation threshold does not lead to further improvements in Exact Diagnosis.
The values remain unchanged for eight of the nine evaluated combinations and decrease from 0.857 to 0.786 for the GRU-layered SOM-VAE with Occlusion.
At the same time, the threshold increases Utility across all evaluated combinations.
This suggests that excluding mode-specific rules based on residuals can help narrow down potential fault causes without necessarily improving Exact Diagnosis.
Across all three relevance variants, CatVAE achieves the highest Utility, although these values are based on fewer anomaly events.
However, the differences in Utility between the three symbolic representations are considerably smaller than those in Exact Diagnosis.
Both SOM-VAE variants therefore identify the correct root cause in substantially more anomaly events while maintaining relatively high Utility.

Across the three evaluation systems, \textit{DeepAutoDiag} derives system descriptions from time-series data that support consistency-based root-cause diagnosis.
In various fault scenarios, the learned diagnosis models can identify the true root cause while substantially reducing the component search space, without requiring manually specified component mappings.
The comparison of CatVAE, SOM-VAE, and GRU-layered SOM-VAE shows that diagnostic performance depends on both the learned symbolic representation and the explainability method.
However, the components relevant to a learned symbolic state do not necessarily correspond to the actual fault causes.
Incorporating deviations from nominal mode-specific behavior can help account for this difference, reflected by the improvements in Exact Diagnosis across several evaluated configurations.
Nevertheless, exact root-cause identification remains challenging in some fault scenarios involving multiple components.

%% file: chapter/7_discussion.tex
\section{Discussion} \label{Sec: Discussion}

The diagnostic performance of the learned system descriptions depends on both the symbolic representation and the extraction of component dependencies.
The following discussion considers these two aspects in relation to their contribution to the automated generation of a diagnosis system description.

The discretization results (Sec.~\ref{sec:Eval_Disc}) on the HAI benchmark show that all three models, CatVAE, SOM-VAE, and GRU-layered SOM-VAE, are capable of learning symbolic state representations from unlabeled multivariate time-series data.
However, the differences between Purity and ARI indicate that a more fine-grained symbolic representation does not necessarily improve the agreement with the underlying operational modes.
With increasing state capacity, the ARI decreases less strongly for the SOM-VAE variants than for the CatVAE.
A possible explanation is that the topological organization of the latent space helps preserve similarities between operational modes even with finer discretizations.
% For diagnosis model learning, the suitability of these representations extends beyond their agreement with the underlying operational modes.
Although Purity and ARI provide insight into the quality of the discretization, the learned representations must also meet the requirements of consistency-based diagnosis.
The learned modes must therefore provide a basis for extracting diagnostically relevant component dependencies and modeling nominal transition behavior.

The anomaly detection results (Sec.~\ref{sec:Anom_Eval}) illustrate the benefits of modeling these transitions.
While residual-based anomaly detection identifies deviations in the measured signals, transition monitoring captures deviations from the expected sequence of operational modes.
The combination of both symptom sources can therefore reveal anomalies that remain undetected when considering residual information alone.
The extent to which transition information contributes to anomaly detection depends on both the residual model and the learned symbolic representation.
On both HAI and SWaT, the largest improvements were obtained with SOM-VAE-based transition models.
However, identifying these deviations does not establish which components are responsible for the observed abnormal behavior.
For this reason, we assess the diagnostic value of the learned system descriptions separately from anomaly detection performance by assuming the presence of an anomaly symptom within known fault intervals.

Within the diagnosis model, the extracted component dependencies determine which component health assumptions are included in the logical diagnosis rules.
The diagnosis procedure then considers these rules jointly to identify subset-minimal sets of potentially faulty components that restore consistency with the observations.
The results (Sec.~\ref{Sec:Eval_Diag}) show that the suitability of these dependencies varies with the symbolic representation and the explainability method used to derive them.
However, the relevance of a component to the assignment of an observable mode does not necessarily reflect its relevance to the observed fault.
Residual weighting therefore considers both model relevance and deviations from nominal mode-specific behavior when selecting components for the logical rules.
The improvements in Exact Diagnosis observed across the three evaluation systems support this approach.
The additional deviation threshold does not consistently improve diagnostic performance, suggesting that rules associated with smaller deviations may still contain diagnostically relevant information.
Another aspect concerns the temporal resolution of the diagnostic symptoms. 
Since both the global reconstruction residual and the state-conditioned deviations are computed over the entire diagnosis window, the resulting diagnostic evidence may be influenced by the presence of multiple observable modes. 
A more fine-grained association of deviations with individual modes could further improve the specificity of the learned diagnosis rules.

Additional requirements arise when diagnosing simultaneous faults.
Although consistency-based diagnosis can handle multi-fault scenarios in principle \cite{reiter1987theory, de1987diagnosing}, the resulting diagnoses depend on the component dependencies represented in the logical rules.
If the learned rules do not provide sufficiently distinct constraints on the health of individual components, a combination of faulty components may not be identifiable as a minimal diagnosis.
This may explain the difficulties observed in the Multi Stage / Multi Point scenario on SWaT.
Future work could therefore explore richer rule representations or hierarchical diagnosis strategies.
Since the current dependency extraction relies on model relevance and deviations from nominal behavior rather than physical causal relationships, incorporating structural or causal information may improve the diagnostic value of the learned dependencies.
Beyond these methodological extensions, further studies on larger industrial systems with more complex component interactions and noisier operating conditions would help evaluate the generalizability of the methodology.

%% file: chapter/8_conclusion.tex
\section{Conclusion} \label{Sec: Conclusion}

In this work, we present \textit{DeepAutoDiag}, a methodology for the automated generation of predicate logic system descriptions from multivariate time-series data, enabling root-cause diagnosis without relying on manually constructed system models or comprehensive fault data. 
The approach addresses two research questions concerning the structured symbolic discretization of sequential time-series data (RQ1) and the extraction of diagnostically relevant component dependencies from learned symbolic states (RQ2).
\textit{DeepAutoDiag} was evaluated across three systems of varying complexity, namely the HAI benchmark comprising ten simulated datasets, the SWaT water treatment testbed, and the real-world ECLSS on the International Space Station.
The results show that the learned system descriptions support consistency-based root-cause diagnosis across all three systems.

To address RQ1, we extended the SOM-VAE with GRU layers to learn topologically organized symbolic states from sequential time-series data.
The evaluation shows that both state capacity and sequence length influence the quality of the learned representations.
These representations provide the basis for learning nominal transition behavior and extracting component dependencies.
Building on these symbolic states, we addressed RQ2 by combining model relevance with deviations from nominal mode-specific behavior in \textit{DiscExplain}.
Considering these deviations improves Exact Diagnosis in most configurations without requiring manually specified component-to-mode mappings.

Overall, the findings indicate that \textit{DeepAutoDiag} reduces the need for manual diagnosis model construction by deriving logical system descriptions from nominal operational time-series data and maintenance.
At the same time, the logical representation preserves the interpretability of consistency-based diagnosis.
This is particularly relevant for cyber-physical systems in which system configurations change over time, manual modeling is costly, or complete expert knowledge is unavailable.
Nevertheless, exact diagnosis remains challenging in fault scenarios involving multiple components.
Future work should therefore focus on improving the learned component dependencies and their representation in the logical diagnosis rules.